\documentclass{article}

\usepackage[preprint]{corl_2026} 

\usepackage{amsmath}
\usepackage{amssymb}
\usepackage{booktabs}
\usepackage{graphicx}
\usepackage{subcaption}
\usepackage{algorithm}
\usepackage{algpseudocode}
\usepackage{wrapfig}
\usepackage{booktabs}

\title{
Value Sim-to-Real: Simulation Values \\ for Efficient Real-World RL
}

\author{
  Weijun Dong$^{1,}$\thanks{Equal Contribution \quad $^{\dagger}$Equal Advising} \quad Yilin Wang$^{1,*}$ \quad Jiawei Fu$^{1}$ \quad Yuchen Zhou$^{2}$\\
  \textbf{\quad Henrik I. Christensen$^{1}$ \quad Zhao-Heng Yin$^{3,\dag}$
  \quad Hao Su$^{4,\dag}$}\\
  $^1$ University of California, San Diego \quad $^2$ University of Pennsylvania \\
  $^3$ University of California, Berkeley \quad $^4$ Sudo AI GmbH
}

\hypersetup{
  pdftitle={Value Sim-to-Real: Simulation Values for Efficient Real-World RL},
  pdfauthor={Weijun Dong, Yilin Wang, Jiawei Fu, Yuchen Zhou, Henrik I. Christensen, Zhao-Heng Yin, Hao Su},
  pdfsubject={}
}

\begin{document}
\maketitle


\begin{abstract}
Real-world reinforcement learning (RL) is a promising approach for advancing robotic manipulation, but how to obtain informative and robust reward signals remains a central challenge.
Recent works have explored reward models trained on real robotic data to enable efficient real-world RL.
However, this formulation can be expensive and infeasible due to the high-dimensional state space and its dependence on high-quality human data collection or annotation. 
In this paper, we propose Value Sim-to-Real~(VSR), a novel framework that learns state-value functions in simulation to provide dense reward guidance for real-world RL.
Specifically, VSR employs a systematic data generation pipeline to train these value functions with broad coverage of task-relevant states and automatically computed, fine-grained value supervision.
We evaluate our method with both sim-to-sim and sim-to-real experiments on several vision-based contact-rich tasks.
We show that VSR learns smooth value functions that strongly correlate with task progress and improves the performance and sample efficiency of downstream RL.
Project page: \href{https://value-sim2real.github.io}{value-sim2real.github.io}.

\end{abstract}




	




\section{Introduction}
Real-world Reinforcement Learning~(RL) allows robots to master complex manipulation skills on their own, bypassing the limitations of imperfect human demonstrations~\cite{luo2025precise,pi06vla,li2025gr,lei2025rl,xu2026rl}. This approach optimizes policies through real-world trial and error by maximizing cumulative task rewards. However, designing these reward functions remains a major bottleneck. Manually defining rewards is challenging, often requiring complex systems engineering (such as detecting precise object states) and risking unintended reward-hacking behaviors.  

To address this challenge, recent works have explored data-driven reward models trained on real-world robotics datasets \cite{zhang2025rewind, chen2025sarm, tan2025robo, zhai2025vision, liang2026robometer, lee2026roboreward}. The core paradigm relies on collecting extensive expert robot trajectories or video demonstrations to learn a \textit{progress-based model} that outputs task-progress signals, which subsequently serve as the reward signal. Nevertheless, this paradigm faces fundamental limitations. First, manipulation tasks have large state spaces spanning numerous combinations of object poses, of which real-world data covers only a small subset. This subset is typically biased toward successful executions, underrepresenting failures and edge cases, and some unstable or unsafe states are hard to capture even with deliberate effort. As a result, a progress-based reward model trained on real-world data often generalizes poorly to unseen states, producing noisy or even erroneous guidance. Second, training a reliable reward model assumes access to high-quality trajectory supervision. This requires near-optimal demonstrations or careful post-hoc manual progress labeling, an assumption that is often expensive and impractical. Without such careful curation, the progress signal can also become noisy or suboptimal, which harms the final policy learning outcome. These limitations raise a central question for reward learning: how can we broadly cover the states that a real-world policy may encounter, and obtain reliable progress estimates for them?

Simulation offers a promising way to address both limitations: diverse states can be generated at scale, and task progress can be measured without human involvement.
We therefore propose \textit{Value Sim-to-Real~(VSR)}, which leverages simulation to learn a reliable state-value function that can serve as dense reward guidance in real-world RL.
Specifically, VSR employs a systematic data generation pipeline that iteratively expands a set of feasible states while optimizing a simulation policy on the evolving state distribution.
The expanded states broadly cover the task-relevant state space, including those rarely seen or hard to collect in real-world data.
Furthermore, by rolling out the well-trained simulation policy from these states, we obtain automatically computed, fine-grained progress supervision, avoiding the noise and ambiguity of manually annotated progress labels in real-world datasets.
We then distill these labels into a point-cloud value function for transfer to the real world.
Across three real-world tasks, VSR outperforms real-world RL baselines using alternative rewards by at least 14.0 percentage points on average. Both quantitative and qualitative evaluations further show that the transferred value function reliably reflects real-world task progress. In sim-to-sim experiments, VSR also achieves the highest average final success rate across the three tasks.

In summary, our main contributions are as follows:
\begin{itemize}
    \item We introduce a systematic data generation pipeline for learning state-value functions in simulation, which provides broad coverage of task-relevant states together with fine-grained value supervision for them.
    \item We validate the effectiveness of the simulation-learned value functions by transferring them to real-world RL as a reward-shaping signal, improving downstream performance on three contact-rich manipulation tasks.
\end{itemize}

\begin{figure*}
    \centering
    \includegraphics[width=\linewidth]{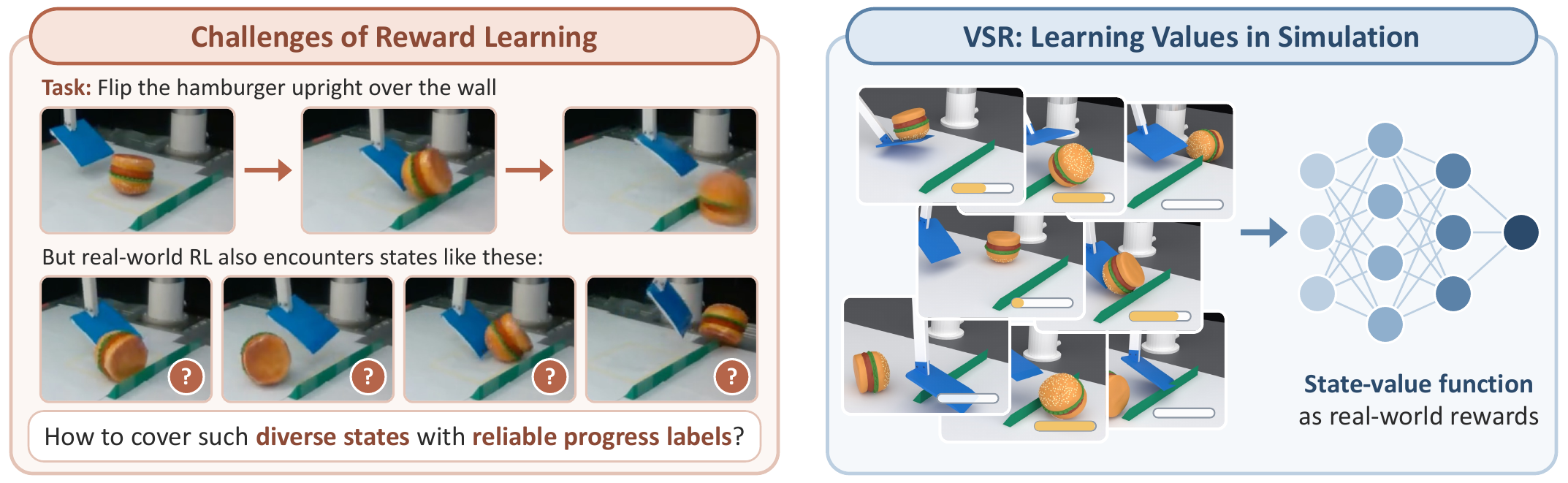}
    \vspace{-0.35cm}
    \caption{\textbf{Challenges of reward learning for real-world RL.}
Left: Taking the Flip Hamburger task as an example, real-world RL explores diverse states that deviate from optimal behavior.
An effective reward model must guide RL across all of them, yet such a model is difficult to learn from real-world data alone.
Right: VSR leverages simulation to broadly cover such states with reliable progress estimates, learning a state-value function that serves as dense real-world reward guidance.}
    \label{fig:placeholder}
    \vspace{-0.4cm}
\end{figure*}

\section{Related Work}

\textbf{Learning Reward Models.}
Early attempts to learn rather than hand-design rewards center on inverse RL and generative adversarial imitation \cite{ng2000algorithms,abbeel2004apprenticeship,ziebart2008maximum,ho2016generative}. 
However, their recovered rewards are often just non-stationary byproducts of distribution matching and cannot be reused for downstream RL.
More recently, large vision-language models have made it possible to elicit rewards zero-shot from pretrained models without task-specific data \cite{wang2024rl,ma2025vision,chen2026topreward}, yet these signals are weakly grounded in physical dynamics and often too coarse or noisy for precise manipulation.
The most prevalent paradigm trains progress- or value-based reward models on large-scale real-robot and human trajectories, yielding dense, task-grounded rewards for real-world RL \cite{zhang2025rewind,chen2025sarm,tan2025robo,zhai2025vision,liang2026robometer,lee2026roboreward}.
However, real-world data covers only a low-dimensional slice of the manipulation state space and rarely includes critical states such as stuck objects, so these models generalize poorly off-distribution.
They also presuppose near-optimal demonstrations or careful progress labeling.
Although recent methods reduce this dependence via trajectory preferences or in-context transfer \cite{zhai2025vision,liang2026robometer}, the resulting supervision remains noisy and the quality bottleneck persists \cite{tian2026position}.
In contrast, VSR sources its reward from simulation, which provides both broad state coverage and precise, fine-grained progress supervision, thereby alleviating both bottlenecks at once.

\textbf{Sim-to-Real for Robotic Manipulation.}
Sim-to-real transfer leverages large-scale, low-cost simulation to acquire knowledge for real-world deployment, and existing methods differ mainly in what they transfer. The most common target is the policy itself, typically transferred via domain and dynamics randomization \cite{tobin2017domain,peng2018sim,huang2025best}, which has enabled tasks ranging from generalizable grasping and pick-and-place across diverse objects and embodiments \cite{singh2024dextrah,lin2025sim,he2025viral,deshpande2026molmob0t} to contact-rich dexterous manipulation \cite{akkaya2019solving,andrychowicz2020learning,handa2023dextreme,yin2025dexteritygen,wan2025lodestar,yin2026emergent}.
As direct policy transfer is brittle under unmodeled contacts and dynamics mismatch, another line transfers auxiliary structure to bootstrap real-world learning, including exploration priors \cite{wagenmaker2024overcoming,wu2025simlauncher}, latent action spaces \cite{hu2025slac}, and world models \cite{wang2025recipe}.

Our work is most closely related to SGFT~\cite{yin2025rapidly} and SimDist~\cite{levy2026simulation}, which likewise transfer a value learned in simulation to guide real-world learning.
VSR differs from them mainly in how the value's training states are obtained.
SGFT reuses the value learned during standard simulation RL, so its coverage is limited to the states that RL exploration happens to visit.
SimDist diversifies its data by injecting short action perturbations into rollouts of a fixed expert and its earlier checkpoints, so its states remain local deviations around these policies' trajectories.
OmniReset~\cite{yin2026emergent} also explores a broad range of states by resetting simulation RL to states sampled from manually specified distributions, but such distributions are difficult to define for tasks with complex intermediate contact states.
VSR instead automatically expands its training states via noisy policy rollouts and co-trains the policy on them, yielding broad coverage with fine-grained time-to-success labels.

\textbf{Real World RL.}
Reinforcement learning lets robots surpass demonstration performance, discovering faster and more reliable behaviors through real-robot practice. 
A first line studies the RL algorithm itself \cite{hu2023imitation, lei2025rl, wagenmaker2025steering} or how to fine-tune pretrained policies through online RL, including offline-RL policies \cite{zhou2025efficient} and large-scale VLAs \cite{xiao2025self, guo2025improving, li2025gr, xu2026rl}.
Another thread introduces a human-in-the-loop setting, where operator interventions during autonomous execution make real-world training safe and sample-efficient \cite{luo2025precise, pi06vla}. From another angle, RLFP focuses on the source of guiding priors rather than the RL mechanism itself, deriving policy, value, and reward priors from pretrained foundation models \cite{ye2023reinforcement}. We share this perspective but derive value signals from simulation, which offers broader state coverage and more task-grounded guidance than internet-pretrained priors.

\begin{figure*}[t]
    \centering
    \includegraphics[width=0.95\linewidth]{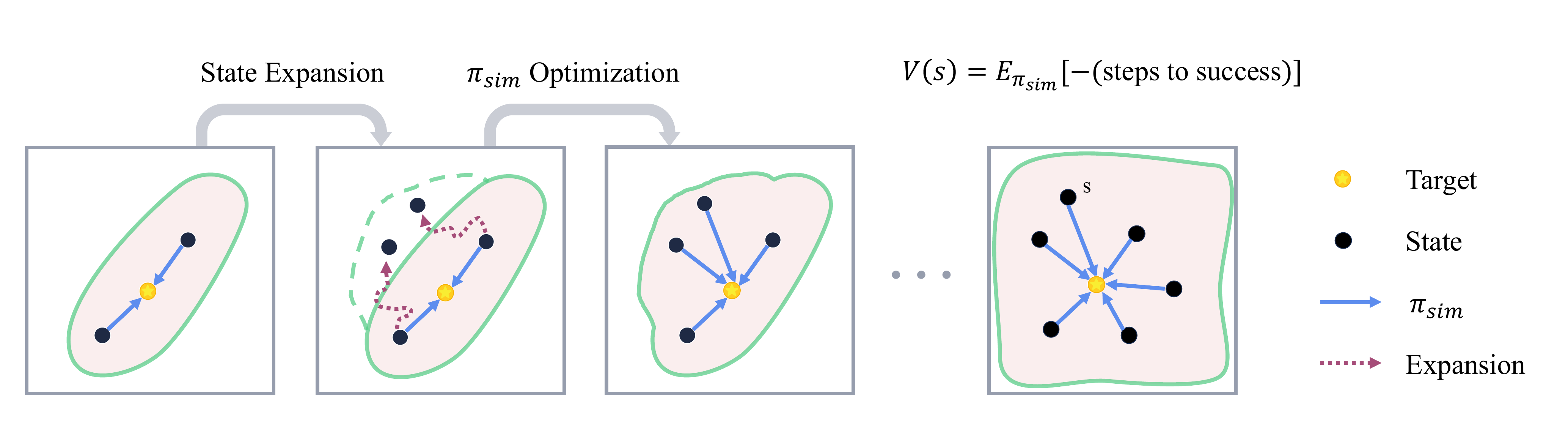}
    \vspace{-0.2cm}
    \caption{\textbf{Overview of iterative state expansion and policy optimization.}
Green boundary indicates the current coverage of the state buffer.
Starting from the initial reset range, simulation policy $\pi_{\mathrm{sim}}$ explores novel states by noisy rollouts.
Accepted states are added to the state buffer and used to further optimize $\pi_{\mathrm{sim}}$, forming an iterative loop between state expansion and policy improvement.}
    \label{fig:knnppo-demo}
    \vspace{-0.4cm}
\end{figure*}

\section{Method}

Learning a reliable value model for real-world reward guidance requires broad coverage of task-relevant states and informative value supervision.
VSR first alternates state expansion with policy optimization to build a diverse state buffer and train a simulation policy over this expanding distribution (Sec.~\ref{sec:expand}).
We then roll out the resulting policy from the buffer states to obtain time-to-success labels, which supervise a vision-based value model (Sec.~\ref{sec:value}).
Finally, we transfer the learned value model to shape rewards for real-world RL (Sec.~\ref{section:real-world_RL}).

\subsection{Learning Value Model in Simulation}
\label{section:value_learning}

\textbf{Problem formulation.} We formulate robotic manipulation as a Markov decision process (MDP) 
$\mathcal{M} = (\mathcal{S}, \mathcal{A}, P, r, \gamma, \mathcal{G}, \mathcal{S}_0)$, where $\mathcal{S}$ and $\mathcal{A}$ denote the state and action spaces, $P(s'|s,a)$ the transition dynamics, $r(s,a)$ the reward function, and $\gamma \in [0,1]$ the discount factor.
Let $\mathcal{G} \subseteq \mathcal{S}$ denote the set of task-success states, and $\mathcal{S}_0 \subseteq \mathcal{S}$ the set of initial states constructed to mirror the configurations from which the real-world task might start. 
In simulation, $\mathcal{S}$ corresponds to privileged simulator states, which are fully observable and serve as the basis for both our state expansion and the input to the simulation policy.

\textbf{Value objective.} We measure task progress by the expected number of remaining steps to success under an optimal policy:
\begin{equation}
V^*(s) = -\min_{\pi}\, \mathbb{E}_{\pi}\!\left[T_{\mathrm{succ}} \mid s_0 = s\right],
\label{eq:value_obj}
\end{equation}
where $T_{\mathrm{succ}}$ is the first step at which $s_t \in \mathcal{G}$.
Equivalently, $V^*$ is the optimal value function of $\mathcal{M}$ with $r(s,a) = -1$ at every step, $\gamma = 1$, and termination upon reaching $\mathcal{G}$.
To learn a value function that approximates $V^*$ reliably, we need value labels over a broad set of diverse, task-relevant states that a real-world policy may encounter.

\subsubsection{Iterative State Expansion and Policy Optimization}

\label{sec:expand}

\textbf{Overview.} We maintain a feasible-state buffer $\mathcal{B}$, initialized from $\mathcal{S}_0$, and a policy $\pi_{\text{sim}}$ trained from states in the buffer.
The procedure proceeds in repeated expand-then-optimize cycles, as shown in Fig.~\ref{fig:knnppo-demo}.
At round $i$, we first use the current policy $\pi_{\text{sim}}^{(i)}$ to explore from states in $\mathcal{B}^{(i)}$ and add accepted candidate states to obtain an expanded buffer $\mathcal{B}^{(i+1)}$.
We then update the policy with PPO using initial states partially from $\mathcal{B}^{(i+1)}$, producing $\pi_{\text{sim}}^{(i+1)}$. The procedure is summarized in Algorithm~\ref{alg:vsr}.

\begin{wrapfigure}{r}{0.58\columnwidth}
\vspace{-22pt}
\begin{minipage}{0.58\columnwidth}
\begin{algorithm}[H]
\caption{State Expansion with Policy Updates}
\label{alg:vsr}
\begin{algorithmic}[1]
\State \textbf{Input:} Policy $\pi_{\mathrm{sim}}$; Initial States $\mathcal{S}_0$
\State \textbf{Output:} Expanded Buffer $\mathcal{B}$; Final Policy $\pi_{\mathrm{sim}}$
\State $\mathcal{B}\leftarrow \mathcal{S}_0$;
\For{$i=1,\ldots,N_{\mathrm{round}}$}
    \State $\mathcal{B}^{\text{new}}\leftarrow \emptyset$;
    \For{$j=1,\ldots,N_{\mathrm{expand}}$}
        \State $s_{\mathrm{seed}}\sim\mathrm{Unif}\{s\in\mathcal{B}: \pi_{\mathrm{sim}}\text{ succeeds from }s\}$;
        \State $n_{\mathrm{step}}\sim \mathrm{Unif}[1,T]$;
        \State $s_{\mathrm{cand}} \leftarrow \mathrm{NoisyRollout}(\pi_{\mathrm{sim}}, s_{\mathrm{seed}}, n_{\mathrm{step}})$;
        \If{$d_{\mathrm{KNN}}(s_{\mathrm{cand}},\mathcal{B})>\epsilon$}
            \State $\mathcal{B}\leftarrow \mathcal{B}\cup\{s_{\mathrm{cand}}\}$;
            \State $\mathcal{B}^{\text{new}}\leftarrow \mathcal{B}^{\text{new}}\cup\{s_{\mathrm{cand}}\}$;
        \EndIf
    \EndFor
    \State $\mathcal{B}^{\text{old}}\leftarrow \mathcal{B}\setminus \mathcal{B}^{\text{new}}$;
    \State $\rho_{\mathcal{B}}\leftarrow
    \frac{1}{2}\mathrm{Unif}(\mathcal{B}^{\text{new}})
    +\frac{1}{2}\mathrm{Unif}(\mathcal{B}^{\text{old}})$;
    \State Update $\pi_{\mathrm{sim}}$ with PPO starting from $\rho_{\mathcal{B}}$.
\EndFor
\end{algorithmic}
\end{algorithm}
\end{minipage}
\vspace{-10pt}
\end{wrapfigure}

\textbf{Expanding the buffer.}
As generating an arbitrary yet valid simulation state is hard, our idea is to explore novel states by starting from states already in $\mathcal{B}$. Concretely, we sample a seed state $s_{\text{seed}}$ from $\mathcal{B}$ and, starting from it, roll out $\pi_{\text{sim}}$ with added Gaussian noise $\mathcal{N}(0, 1)$ to each action dimension for a random number of steps; we take the resulting final state as a candidate $s_{\text{cand}}$. To avoid accumulating near-duplicates, we add $s_{\text{cand}}$ to $\mathcal{B}$ only when its $k$-nearest-neighbor distance to existing states based on object and end-effector poses in the privileged state space exceeds a threshold. 
We also discard candidates with task objects outside a predefined 3D workspace whose horizontal bounds approximately match the reachable range of the robot end effector, preventing the buffer from
being dominated by extreme states from which task completion is unlikely. 
Additionally, to prevent expanding from states that are too hard or unrealistic for the current policy, we require that $\pi_{\text{sim}}$ has a non-zero success rate from $s_{\text{seed}}$. 

\textbf{Optimizing the policy.}
We train $\pi_{\text{sim}}$ with PPO~\cite{schulman2017proximalpolicyoptimizationalgorithms}. 
Instead of sampling initial states uniformly from the entire buffer, we use a balanced reset distribution.
Let $\mathcal{B}^{\text{new}}$ denote the states added in the most recent expansion round, and let $\mathcal{B}^{\text{old}}=\mathcal{B}\setminus\mathcal{B}^{\text{new}}$ denote the previously collected states.
During PPO training, half of the rollouts are initialized from $\mathcal{B}^{\text{new}}$ and the other half from $\mathcal{B}^{\text{old}}$. In other words, the initial state distribution is defined as:
$\rho_{\mathcal{B}}=\frac{1}{2}\mathrm{Unif}(\mathcal{B}^{\text{new}})+\frac{1}{2}\mathrm{Unif}(\mathcal{B}^{\text{old}})$.
The policy is optimized to maximize the expected discounted return under this reset distribution:
\begin{equation}
J(\pi_{\text{sim}}) = \mathbb{E}_{s_0 \sim \rho_{\mathcal{B}},\, \pi_{\text{sim}}}\!\left[\sum_{t=0}^{\infty} \gamma^t r(s_t,a_t)\right].
\label{eq:ppo_obj}
\end{equation}
This balanced sampling emphasizes adaptation to newly discovered states while maintaining training coverage of previously collected states.

The two steps reinforce each other.
The progressively expanding $\mathcal{B}$ acts as a natural curriculum for $\pi_{\text{sim}}$: rather than confronting RL with the full range of states at once, $\pi_{\text{sim}}$ is trained on a gradually widening state distribution, which facilitates policy learning~\cite{tao2024reverse}.
The balanced reset sampling further emphasizes newly added states while retaining coverage of older states, which stabilizes policy optimization.
Conversely, $\pi_{\text{sim}}$ biases state expansion toward task-relevant regions of the state space.
Through this loop, $\mathcal{B}$ grows broadly while $\pi_{\text{sim}}$ becomes a strong rollout policy for value labeling in the next stage.
Details are provided in the Appendix Sec.~\ref{sec:ppo_exp_algo}.

\subsubsection{Value Labeling and Distillation}
\label{sec:value}

We use the final $\pi_{\mathrm{sim}}$ as an approximation of the optimal policy in Eq.~\eqref{eq:value_obj}.
From each $s \in \mathcal{B}$, we roll out $\pi_{\mathrm{sim}}$ and use the negative number of steps to success, $-T_{\mathrm{succ}}$, as its label $y(s)$. Rollouts that fail within horizon $H$ are assigned $y(s)=-H$.

Then, we distill these values into a vision-based value function $V_\psi$. Denoting the corresponding observation of $s$ as $o_s$, we train $V_\psi$ to predict $y(s)$ from $o_s$.
To reduce the visual sim-to-real gap, $o_s$ is represented as a point cloud augmented with per-point object segmentation labels, obtained from a segmentation tracker~\cite{xiong2025efficient}. Rather than regressing a scalar value directly, we adopt distributional value prediction \cite{bellemare2017distributional}: the target range is partitioned into $K$ uniform bins, the network outputs a categorical distribution over them and is trained by minimizing the cross-entropy loss. The scalar estimate is taken as the expectation over the bin centers. The resulting $V_\psi$ transfers to the real world, where it guides downstream RL (Section~\ref{section:real-world_RL}). Details are provided in the Appendix Sec.~\ref{sec:value_label_dist}.

\subsection{Real-world Reinforcement Learning} 
\label{section:real-world_RL}

To evaluate the effectiveness of value function transfer, we integrate the simulation-trained value function into a real-world RL pipeline.
In the real world, we assume only a sparse binary task signal, provided in practice by a human operator: every step receives $r_{\text{binary}} = -1$, and the episode terminates when the operator marks success. Used alone, this signal makes credit assignment difficult. Similar to the additive reward formulation used in Robometer~\cite{liang2026robometer}, we augment the task reward with the learned value function $V_\psi$: at each step, the shaped reward is
$r_{\text{real}}(o)=V_\psi(o)+\alpha\,r_{\text{binary}}$,
where $V_\psi(o)$ is normalized to $[-1, 0]$, and $\alpha$ is a trade-off coefficient.

We instantiate online RL with DSRL \cite{wagenmaker2025steering}, which keeps a pretrained base diffusion policy frozen and trains a steering policy to bias its sampling. The real-world policies take RGB images and the robot's proprioception as input, while $V_\psi$ provides the value from a separate point-cloud observation. Implementation details are provided in the Appendix Sec.~\ref{sec:online_rl}.

\section{Experiments}

We evaluate the effectiveness and efficiency of VSR on three manipulation tasks.
Following the experimental setup in Section~\ref{sec:exp_setup}, we present real-world and sim-to-sim RL results in Section~\ref{sec:main_results} and assess real-world value transfer quantitatively and qualitatively in Section~\ref{sec:value_transfer}.
Finally, Section~\ref{sec:ablation} examines the coverage and characteristics of the expanded states and ablates key components of state expansion to assess their impact on downstream RL performance.

\subsection{Experimental Setup}
\label{sec:exp_setup}

We use a 7-dof xArm7 robot with a parallel-jaw gripper. The robot is controlled by a differential IK controller, while the action for gripper is the absolute target position. Our perception system consists of three Intel RealSense D435 cameras: two fixed workspace cameras mounted on the table and one wrist-mounted camera on the arm.

\begin{wrapfigure}{r}{0.53\columnwidth}
    \centering
    \vspace{-0.38cm}

    \begin{subfigure}[t]{0.32\linewidth}
        \centering
        \includegraphics[width=\linewidth]{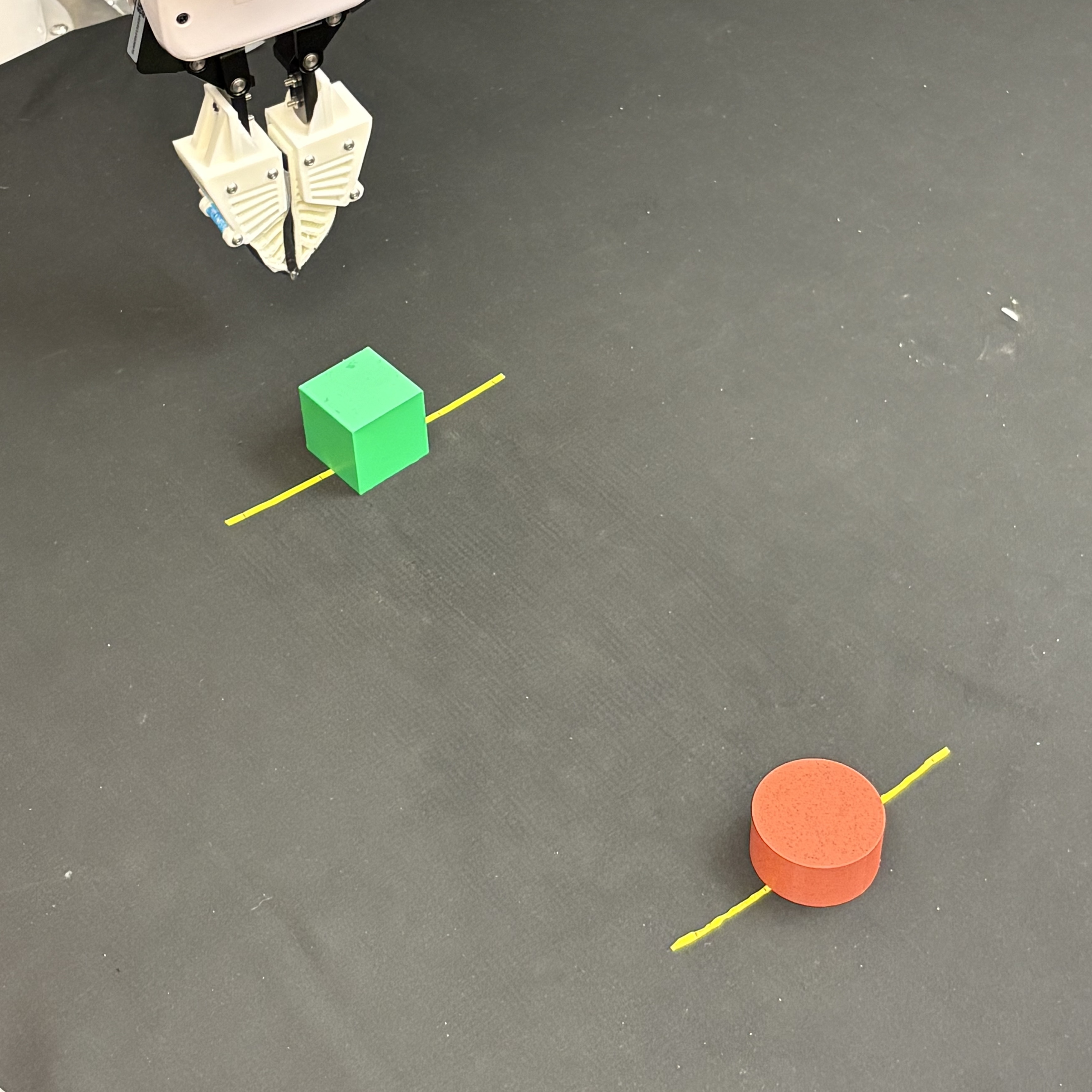}
        \caption{Push Cube}
    \end{subfigure}%
    \hfill
    \begin{subfigure}[t]{0.32\linewidth}
        \centering
        \includegraphics[width=\linewidth]{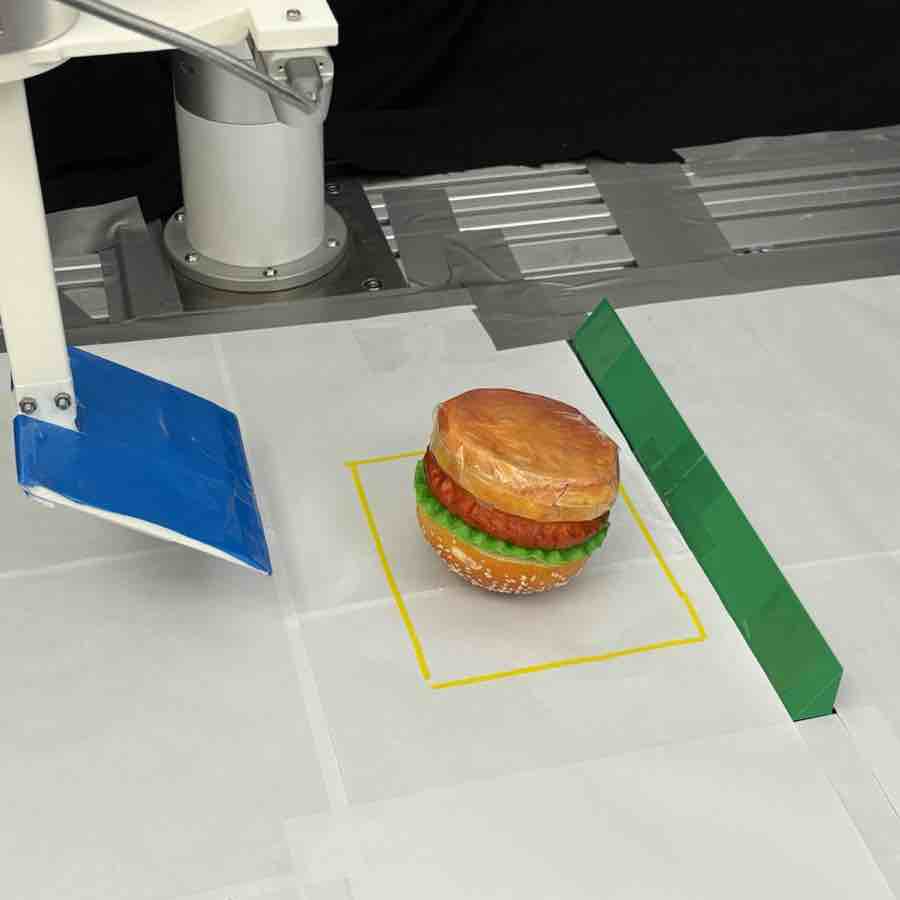}
        \caption{Hamburger}
    \end{subfigure}%
    \hfill
    \begin{subfigure}[t]{0.32\linewidth}
        \centering
        \includegraphics[width=\linewidth]{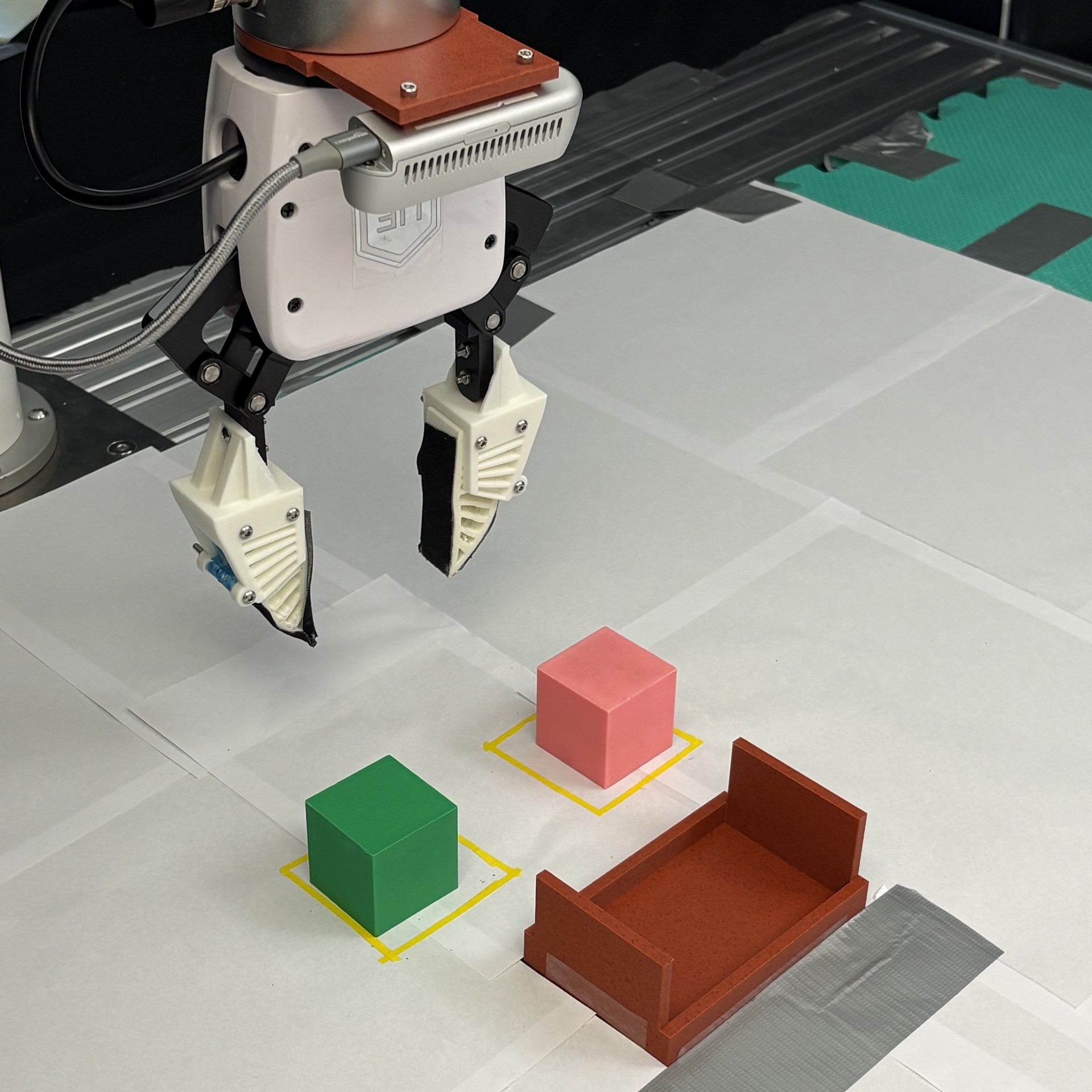}
        \caption{Pack Cubes}
    \end{subfigure}

    \caption{Illustration of three real-world tasks.}
    \label{fig:tasks}
    \vspace{-4mm}
\end{wrapfigure}
We evaluate our method and the baselines on three manipulation tasks in both sim-to-real and sim-to-sim transfer settings. 
The real-world tasks are shown in Fig.~\ref{fig:tasks} (additional details in the Appendix Sec.~\ref{sec:tasks_details}), and the simulation environments are built in SAPIEN~\cite{xiang2020sapien}.
For real-world experiments, the DSRL base diffusion policy is pretrained on 15, 10, and 30 demonstrations for Push Cube, Flip Hamburger, and Pack Cubes, respectively, before further improvement via online RL.

\textbf{Task 1: Push Cube.}
The robot must push a cube to a target cylinder using the gripper.
The cube and the target cylinder are randomized along two parallel $15~\mathrm{cm}$ lines separated by $20~\mathrm{cm}$. In the sim-to-sim setting, we calibrated the frictions in the environment to mimic sim-to-real gap.

\textbf{Task 2: Flip Hamburger.}
The robot must use the shovel to push an initially upside-down hamburger toward a triangular wall, flip it over the wall, and make it land upright.
The hamburger is randomly initialized within a $15~\mathrm{cm} \times 20~\mathrm{cm}$ rectangular region. In the sim-to-sim setting, we adjust the height of the wall to imitate sim-to-real gap. 

\textbf{Task 3: Pack Cubes.}
The robot must pick up two $4~\mathrm{cm}$ cubes and place them into a $10~\mathrm{cm}$-wide container, with the pink cube on the right and the green cube on the left. Each cube is randomly initialized within a $6~\mathrm{cm}\times6~\mathrm{cm}$ region. For sim-to-sim transfer, we reduce the target controller's stiffness and damping to create a dynamics gap.

\textbf{Baselines and Metrics.} We compare against: (1) A direct sim-to-real policy trained on the same trajectories and using the same backbone as our value model, with its categorical value head replaced by an MLP action head; (2) The base diffusion policy trained with provided target-domain demonstrations. (3) DSRL with binary or off-the-shelf Robometer rewards. For sim-to-sim, we additionally include: (4) DSRL + Demo-trained Progress Model, whose progress model shares our value-model architecture and is trained on target-simulator demonstrations; and (5) DSRL + SGFT Value, which replaces our value function with one trained by SGFT \cite{yin2025rapidly} in the source simulator. Since SGFT's codebase does not support point-cloud inputs, its value function instead takes privileged states from the target simulator as input. 

For real-world experiments, we report success rate~(SR) and task completion time~(CT). For sim-to-sim experiments, we report success-rate curves over $50{,}000$ environment steps.

\begin{table}[t]
\centering
\renewcommand{\arraystretch}{1.2}
\setlength{\tabcolsep}{5pt}
\newcommand{\hd}[1]{{\footnotesize #1}}

\caption{Evaluation results on 3 real-world tasks. All real-world RL methods use 150 online trajectories for Push Cube and Flip Hamburger, and 120 for Pack Cubes. We report \textit{success rate} (SR) and \textit{average completion time over successful trials} (CT, in seconds); for Pack Cubes, we additionally report the \textit{phase-1 success rate} (SR$_{\text{Phase 1}}$). We evaluate the last two checkpoints, each with 25 trials.}
\vspace{0.1cm}

\resizebox{0.8\textwidth}{!}{%
\begin{tabular}{l cc cc ccc}
\toprule
\textbf{Task} & \multicolumn{2}{c}{\hd{\textbf{Push Cube}}} & \multicolumn{2}{c}{\hd{\textbf{Flip Hamburger}}} & \multicolumn{3}{c}{\hd{\textbf{Pack Cubes}}}\\
\cmidrule(lr){2-3} \cmidrule(lr){4-5} \cmidrule(lr){6-8}
 & \hd{SR ($\uparrow$)} & \hd{CT ($\downarrow$)}
 & \hd{SR ($\uparrow$)} & \hd{CT ($\downarrow$)}
 & \hd{SR ($\uparrow$)} & \hd{SR$_{\text{Phase 1}}$ ($\uparrow$)} & \hd{CT ($\downarrow$)}\\
\midrule
Sim-to-real policy       & 24\% & 14.4 & 48\% & 6.2  & 0\%  & 0\%  & - \\
\midrule
Base diffusion policy & 32\% & 16.8 & 48\% & 7.6  & 36\%  & 84\%  & 16.4 \\
\midrule
DSRL + Binary rewards & 46\% & 13.3 & 66\% & 5.4  & 74\%  & 98\%  & 13.9 \\
DSRL + Robometer      & 64\% & 14.3 & 68\% & 5.6  & 70\%  & \textbf{100\%}  & \textbf{13.7}\\
DSRL + Ours           & \textbf{86\%} & \textbf{13.0} & \textbf{74\%} & \textbf{5.1} & \textbf{84\%} & \textbf{100\%} & 14.2 \\
\bottomrule
\end{tabular}%
}

\vspace{-0.2cm}
\label{tab:results}
\end{table}

\begin{figure*}[t]
    \centering
    \includegraphics[width=0.95\linewidth]{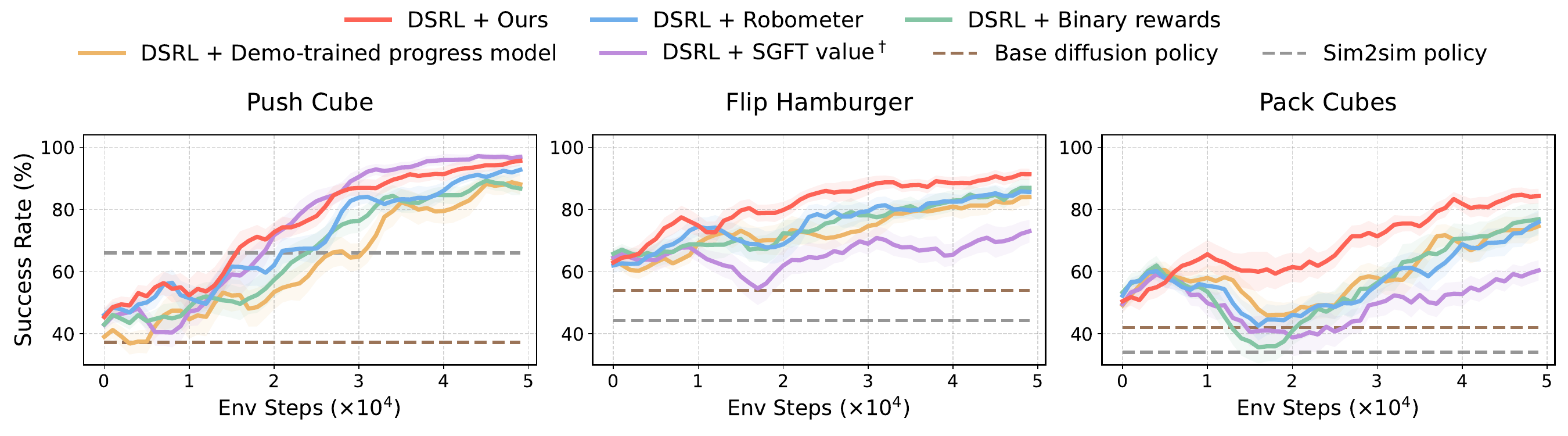}
    \vspace{-0.2cm}
    \caption{Evaluation results on sim-to-sim tasks. For all DSRL-based methods, we report the mean and standard error over eight random seeds. $^\dagger$DSRL + SGFT value is not strictly comparable to VSR, as its value function receives privileged target-simulator states unavailable to VSR.}
    \label{fig:sim2sim_results}
    \vspace{-0.5cm}
\end{figure*}

\subsection{Real-World and Sim-to-Sim RL Results}
\label{sec:main_results}

As shown in Tab.~\ref{tab:results}, with 120-150 online trajectories per task, VSR improves the average success rate across the three tasks by 42.7 percentage points over the base diffusion policy and reduces successful-trial completion time by 23.0\% on average. It achieves the highest success rate on all tasks and outperforms each DSRL baseline by at least 14.0 percentage points on average. 
Despite substantial sim-to-real discrepancies such as the gripper and shovel (soft in real-world and rigid in simulation), and object friction differs between the two domains, VSR achieves strong real-world performance, whereas direct policy transfer remains less successful. Appendix Sec.~\ref{sec:real-rl-curve} shows the curve for real-world training.

The sim-to-sim results in Fig.~\ref{fig:sim2sim_results} show that VSR maintains the highest success rates for most of training on Flip Hamburger and Pack Cubes, indicating strong sample efficiency, while remaining competitive with the best baselines on Push Cube.
Among these baselines, SGFT is particularly relevant as it also transfers a source-simulation value to target-domain. Under the same DSRL framework, 
VSR achieves an average final success rate that is about 13.7 percentage points higher across the three tasks despite the SGFT baseline's access to privileged target-simulator states, consistent with our hypothesis that explicitly expanding state coverage can improve the quality of value guidance.

\newcommand{\vstd}[2]{#1$_{\pm #2}$}
\begin{table}[t]
    \centering
    \caption{Quantifying value functions on real-world data. VOC is reported as $\text{mean} _{\pm\text{standard deviation}}$ across demonstration trajectories; terminal-outcome ranking accuracy is reported as a percentage.}
    \label{tab:realvalue}

    \resizebox{\textwidth}{!}{%
    \begin{tabular}{lcccccc}
        \toprule
        & \multicolumn{3}{c}{VOC on demos (Pearson $r$) $\uparrow$}
        & \multicolumn{3}{c}{Pairwise ranking acc. (\%) $\uparrow$} \\
        \cmidrule(lr){2-4} \cmidrule(lr){5-7}
        Method & Push Cube & Flip Hamburger & Pack Cubes
        & Push Cube & Flip Hamburger & Pack Cubes \\
        \midrule
        Ours
        & \vstd{\textbf{0.97}}{0.01}
        & \vstd{0.78}{0.17}
        & \vstd{\textbf{0.86}}{0.11}
        & \textbf{89.8}
        & \textbf{96.0}
        & \textbf{89.8} \\

        Ours (w/o state expansion)
        & \vstd{0.78}{0.30}
        & \vstd{0.69}{0.42}
        & \vstd{0.83}{0.12}
        & 58.4
        & 93.9
        & 81.7 \\

        Robometer
        & \vstd{0.74}{0.09}
        & \vstd{\textbf{0.85}}{0.10}
        & \vstd{0.79}{0.07}
        & \textbf{89.5}
        & 84.3
        & 83.8 \\
        \bottomrule
    \end{tabular}%
    }

    \vspace{-0.4cm}
\end{table}

\begin{figure*}[t]
    \centering
    \includegraphics[width=1.0\linewidth]{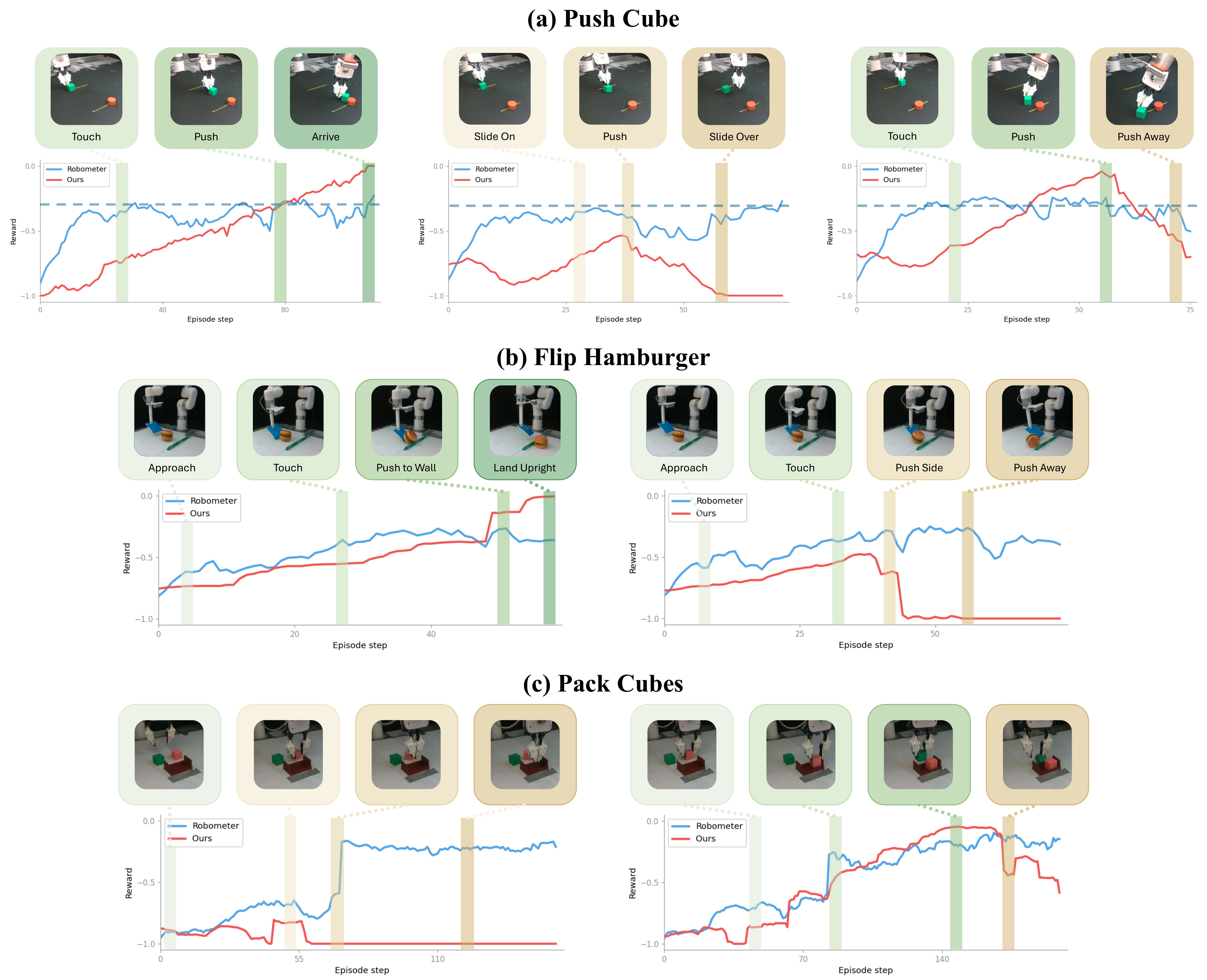}
    \vspace{-1.5em}
    \caption{Qualitative comparison of VSR and Robometer on real-world trajectories. Green backgrounds mark states reflecting progress toward task success, while yellow backgrounds mark execution errors or deviations from successful execution. Across these examples, VSR tracks task progress and responds to setbacks due to manipulation errors, whereas Robometer sometimes assigns high scores prematurely or fails to reflect further progress or errors.}
\label{fig:value}
\vspace{-0.6cm}
\end{figure*}

\subsection{Evaluating Value Transfer to the Real World}
\label{sec:value_transfer}

In this section, we evaluate the quality of the transferred value function in the real world through both quantitative metrics and qualitative trajectory analysis.

\textbf{Quantitative evaluation.} We report two metrics in Tab.~\ref{tab:realvalue}.
(i) \textit{VOC on human expert demonstrations} in Robometer \cite{liang2026robometer}: the per-trajectory Pearson correlation ($\in[-1,1]$, higher is better) between predicted values and expert timestep value (i.e., negative remaining steps-to-success). We outperform Robometer on Push Cube and Pack Cubes, while Robometer is slightly better on Hamburger.

(ii) \textit{Pairwise terminal-outcome ranking accuracy}. We construct a shared evaluation set by subsampling real-world training and evaluation rollouts collected with DSRL + binary rewards and the base diffusion policy. Neither VSR nor Robometer is used to generate these rollouts, separating evaluation-data collection from the models being compared. We evaluate only the final state of each trajectory, assigning an outcome label of failure / success for Push Cube and Flip Hamburger, and phase-1 unfinished / phase-1 only / full success for Pack Cubes. Only pairs with different outcome labels are considered. Ranking accuracy is the fraction of these pairs for which the model assigns a higher value to the state with the higher outcome label. VSR achieves comparable accuracy to Robometer on Push Cube and higher accuracy on Flip Hamburger and Pack Cubes.
Finally, removing state expansion degrades both metrics on all tasks, supporting that the broad simulated coverage is also important for the reliability of the value in the real world.

\textbf{Qualitative evaluation.} Fig.~\ref{fig:value} compares VSR and Robometer on representative real-world trajectories. On smooth successful trajectories in Push Cube (a, left) and Flip Hamburger (b, left), VSR's value increases as the task progresses toward success. 
VSR also reflects manipulation errors and the resulting loss of progress. In Flip Hamburger (b, right), the value drops when the hamburger is pushed aside, while Robometer remains relatively high. VSR exhibits similar value drops when the gripper slides past the cube or pushes it away from the target in Push Cube (a, middle and right), and when the green cube is dropped outside the container in Pack Cubes (c, right).
VSR also distinguishes task progress from gripper motion: in Pack Cubes (c, left), it stays low when the gripper moves above the container without grasping the pink cube, whereas Robometer rises substantially.

Together, these results suggest that VSR provides informative real-world reward guidance by reflecting task progress and errors, helping explain the improved downstream RL performance.

\subsection{Analysis of State Expansion}
\label{sec:ablation}

Here, we analyze the role of iterative state expansion through experiments in simulation.
We first examine the coverage and characteristics of the collected states, and then use controlled ablations to evaluate how individual components contribute to downstream RL performance.

\textbf{Coverage \& characteristics of expanded states.}
On Push Cube, Appendix Fig.~\ref{fig:cover} shows that the collected states broadly cover the task workspace, encompassing diverse combinations of cube poses and robot arm configurations.
Appendix Fig.~\ref{fig:value-demo} further illustrates representative states and the performance of $\pi_{\mathrm{sim}}$ when initialized from them.
Except for one state where the arm is at its reach limit, $\pi_{\mathrm{sim}}$ achieves a 100\% success rate from all other illustrated states.
The average steps to success provide reasonable dense supervision for value learning.

\textbf{Controlled ablations.}
We compare the full method with variants removing:
(1) the $k$NN distance threshold;
(2) the non-zero success-rate filter on seed states, 
(3) the balanced reset distribution, instead sampling uniformly from $\mathcal{B}$;
(4) co-training of $\pi_{\mathrm{sim}}$, keeping the policy fixed during expansion; and
(5) state expansion entirely.
For (5), we collect value-training states along rollouts of $\pi_{\mathrm{sim}}$ from the original task reset distribution, matching the training-set size of the full method. 

\begin{wraptable}{r}{0.56\textwidth}
    \centering
    \vspace{-0.4cm}
    \caption{State expansion ablations on three sim-to-sim tasks. We report the mean (standard error) deterministic success rate (\%) over eight random seeds.}
    \label{tab:ablation}

     \resizebox{\linewidth}{!}{%
    \begin{tabular}{lccc}
        \toprule
        Setting & Push Cube & Flip Hamburger & Pack Cubes \\
        \midrule
        Full method & \textbf{87.4} {\scriptsize (1.8)} & 86.7 {\scriptsize (2.7)} & \textbf{85.2} {\scriptsize (2.1)} \\
        w/o $k$NN threshold     & 83.3 {\scriptsize (2.3)} & 87.1 {\scriptsize (1.5)} & 83.0 {\scriptsize (3.3)} \\
        w/o success filter     & 81.5 {\scriptsize (3.7)} & 76.9 {\scriptsize (1.9)} & 84.3 {\scriptsize (1.0)} \\
        w/o balanced resets    & 83.6 {\scriptsize (2.5)} & 86.0 {\scriptsize (2.4)} & 80.5 {\scriptsize (2.8)} \\
        w/o policy co-training & 80.3 {\scriptsize (3.4)} & \textbf{89.4} {\scriptsize (1.0)} & 79.8 {\scriptsize (3.1)} \\
        w/o state expansion    & 81.8 {\scriptsize (3.0)} & 81.6 {\scriptsize (2.1)} & 81.0 {\scriptsize (1.6)} \\
        \bottomrule
    \end{tabular}%
    }
    \vspace{-0.3cm}
\end{wraptable}
We evaluate all variants after $30{,}000$ DSRL environment steps on Push Cube and Flip Hamburger, and $50{,}000$ steps on Pack Cubes in their respective target simulations.
As shown in Table~\ref{tab:ablation}, removing state expansion consistently lowers mean success rates across all three tasks, supporting our central claim that expanding training-state coverage improves downstream RL through learned value guidance.
Individually removing any of components (1)--(4) also lowers mean success rates on at least two tasks.

\section{Conclusion}

We presented VSR, a framework that learns value functions in simulation and uses them as reward guidance for real-world reinforcement learning.
By combining iterative state expansion, simulation policy optimization, and point-cloud value learning, VSR provides dense task-progress signals without requiring real-world reward-model training.
Across sim-to-sim and sim-to-real experiments, VSR improves sample efficiency and task success, showing that simulation-trained values can be effective reward guidance for real-world robot learning. We further discuss the limitations of the current framework in the Appendix Sec.~\ref{sec:limitation}.


\newpage

\bibliography{ref}  

@article{yin2026emergent,
  title={Emergent Dexterity via Diverse Resets and Large-Scale Reinforcement Learning},
  author={Yin, Patrick and Westenbroek, Tyler and Zhang, Zhengyu and Tran, Joshua and Dagnino, Ignacio and Shilamkar, Eeshani and Mbiziwo-Tiapo, Numfor and Bagaria, Simran and Liu, Xinlei and Mullins, Galen and others},
  journal={arXiv preprint arXiv:2603.15789},
  year={2026}
}

@article{wagenmaker2024overcoming,
  title={Overcoming the sim-to-real gap: Leveraging simulation to learn to explore for real-world rl},
  author={Wagenmaker, Andrew and Huang, Kevin and Ke, Liyiming and Jamieson, Kevin and Gupta, Abhishek},
  journal={Advances in Neural Information Processing Systems},
  volume={37},
  pages={78715--78765},
  year={2024}
}

@inproceedings{yin2025rapidly,
  author    = {Yin, Patrick and Westenbroek, Tyler and Bagaria, Simran and Huang, Kevin and Cheng, Ching-An and Kolobov, Andrey and Gupta, Abhishek},
  title     = {Rapidly Adapting Policies to the Real-World via Simulation-Guided Fine-Tuning},
  booktitle = {International Conference on Learning Representations (ICLR)},
  year      = {2025},
}

@article{zhai2025vision,
  title={A vision-language-action-critic model for robotic real-world reinforcement learning},
  author={Zhai, Shaopeng and Zhang, Qi and Zhang, Tianyi and Huang, Fuxian and Zhang, Haoran and Zhou, Ming and Zhang, Shengzhe and Liu, Litao and Lin, Sixu and Pang, Jiangmiao},
  journal={arXiv preprint arXiv:2509.15937},
  year={2025}
}

@article{huang2025best,
  title={Best of Sim and Real: Decoupled Visuomotor Manipulation via Learning Control in Simulation and Perception in Real},
  author={Huang, Jialei and Yin, Zhaoheng and Hu, Yingdong and Wang, Shuo and Lin, Xingyu and Gao, Yang},
  journal={arXiv preprint arXiv:2509.25747},
  year={2025}
}

@article{yin2025dexteritygen,
  title={Dexteritygen: Foundation controller for unprecedented dexterity},
  author={Yin, Zhao-Heng and Wang, Changhao and Pineda, Luis and Hogan, Francois and Bodduluri, Krishna and Sharma, Akash and Lancaster, Patrick and Prasad, Ishita and Kalakrishnan, Mrinal and Malik, Jitendra and others},
  journal={arXiv preprint arXiv:2502.04307},
  year={2025}
}

@article{hu2025slac,
  title={Slac: Simulation-pretrained latent action space for whole-body real-world rl},
  author={Hu, Jiaheng and Stone, Peter and Mart{\'\i}n-Mart{\'\i}n, Roberto},
  journal={arXiv preprint arXiv:2506.04147},
  year={2025}
}

@inproceedings{tobin2017domain,
  title={Domain randomization for transferring deep neural networks from simulation to the real world},
  author={Tobin, Josh and Fong, Rachel and Ray, Alex and Schneider, Jonas and Zaremba, Wojciech and Abbeel, Pieter},
  booktitle={2017 IEEE/RSJ international conference on intelligent robots and systems (IROS)},
  pages={23--30},
  year={2017},
  organization={IEEE}
}

@inproceedings{peng2018sim,
  title={Sim-to-real transfer of robotic control with dynamics randomization},
  author={Peng, Xue Bin and Andrychowicz, Marcin and Zaremba, Wojciech and Abbeel, Pieter},
  booktitle={2018 IEEE international conference on robotics and automation (ICRA)},
  pages={3803--3810},
  year={2018},
  organization={IEEE}
}

@article{andrychowicz2020learning,
  title={Learning dexterous in-hand manipulation},
  author={Andrychowicz, Marcin and Baker, Bowen and Chociej, Maciek and Jozefowicz, Rafal and McGrew, Bob and Pachocki, Jakub and Petron, Arthur and Plappert, Matthias and Powell, Glenn and Ray, Alex and others},
  journal={The International Journal of Robotics Research},
  volume={39},
  number={1},
  pages={3--20},
  year={2020},
  publisher={SAGE Publications Sage UK: London, England}
}

@article{akkaya2019solving,
  title={Solving rubik's cube with a robot hand},
  author={Akkaya, Ilge and Andrychowicz, Marcin and Chociej, Maciek and Litwin, Mateusz and McGrew, Bob and Petron, Arthur and Paino, Alex and Plappert, Matthias and Powell, Glenn and Ribas, Raphael and others},
  journal={arXiv preprint arXiv:1910.07113},
  year={2019}
}

@inproceedings{handa2023dextreme,
  title={Dextreme: Transfer of agile in-hand manipulation from simulation to reality},
  author={Handa, Ankur and Allshire, Arthur and Makoviychuk, Viktor and Petrenko, Aleksei and Singh, Ritvik and Liu, Jingzhou and Makoviichuk, Denys and Van Wyk, Karl and Zhurkevich, Alexander and Sundaralingam, Balakumar and others},
  booktitle={2023 IEEE International Conference on Robotics and Automation (ICRA)},
  pages={5977--5984},
  year={2023},
  organization={IEEE}
}

@article{lin2025sim,
  title={Sim-to-real reinforcement learning for vision-based dexterous manipulation on humanoids},
  author={Lin, Toru and Sachdev, Kartik and Fan, Linxi and Malik, Jitendra and Zhu, Yuke},
  journal={arXiv preprint arXiv:2502.20396},
  year={2025}
}

@article{wang2025recipe,
  title={A recipe for efficient sim-to-real transfer in manipulation with online imitation-pretrained world models},
  author={Wang, Yilin and Li, Shangzhe and Niu, Haoyi and Fu, Jiawei and Huang, Zhiao and Zhang, Weitong and Su, Hao},
  journal={arXiv preprint arXiv:2510.02538},
  year={2025}
}

@misc{pi06vla,
      title={{$\pi^{*}_{0.6}$}: a {VLA} {That} {Learns} {From} {Experience}}, 
      author={{Physical Intelligence}},
      year={2025},
      eprint={2511.14759},
      archivePrefix={arXiv},
      primaryClass={cs.LG},
      url={https://arxiv.org/abs/2511.14759}, 
}

@article{li2025gr,
  title={Gr-rl: Going dexterous and precise for long-horizon robotic manipulation},
  author={Li, Yunfei and Ma, Xiao and Xu, Jiafeng and Cui, Yu and Cui, Zhongren and Han, Zhigang and Huang, Liqun and Kong, Tao and Liu, Yuxiao and Niu, Hao and others},
  journal={arXiv preprint arXiv:2512.01801},
  year={2025}
}

@article{xu2026rl,
  title={RL Token: Bootstrapping Online RL with Vision-Language-Action Models},
  author={Xu, Charles and Springenberg, Jost Tobias and Equi, Michael and Amin, Ali and Esmail, Adnan and Levine, Sergey and Ke, Liyiming},
  journal={arXiv preprint arXiv:2604.23073},
  year={2026}
}

@article{luo2025precise,
  title={Precise and dexterous robotic manipulation via human-in-the-loop reinforcement learning},
  author={Luo, Jianlan and Xu, Charles and Wu, Jeffrey and Levine, Sergey},
  journal={Science Robotics},
  volume={10},
  number={105},
  pages={eads5033},
  year={2025},
  publisher={American Association for the Advancement of Science}
}

@article{lei2025rl,
  title={Rl-100: Performant robotic manipulation with real-world reinforcement learning},
  author={Lei, Kun and Li, Huanyu and Yu, Dongjie and Wei, Zhenyu and Guo, Lingxiao and Jiang, Zhennan and Wang, Ziyu and Liang, Shiyu and Xu, Huazhe},
  journal={arXiv preprint arXiv:2510.14830},
  year={2025}
}

@misc{schulman2017proximalpolicyoptimizationalgorithms,
      title={Proximal Policy Optimization Algorithms}, 
      author={John Schulman and Filip Wolski and Prafulla Dhariwal and Alec Radford and Oleg Klimov},
      year={2017},
      eprint={1707.06347},
      archivePrefix={arXiv},
      primaryClass={cs.LG},
      url={https://arxiv.org/abs/1707.06347}, 
}

@article{tian2026position,
  title={Position: Good embodied reward models need bad behavior data},
  author={Tian, Ran and Wu, Yilin and Bajcsy, Andrea},
  journal={arXiv preprint arXiv:2606.01036},
  year={2026}
}

@article{lee2026roboreward,
  title={RoboReward: General-Purpose Vision-Language Reward Models for Robotics},
  author={Lee, Tony and Wagenmaker, Andrew and Pertsch, Karl and Liang, Percy and Levine, Sergey and Finn, Chelsea},
  journal={arXiv preprint arXiv:2601.00675},
  year={2026}
}

@article{liang2026robometer,
  title={Robometer: Scaling general-purpose robotic reward models via trajectory comparisons},
  author={Liang, Anthony and Korkmaz, Yigit and Zhang, Jiahui and Hwang, Minyoung and Anwar, Abrar and Kaushik, Sidhant and Shah, Aditya and Huang, Alex S and Zettlemoyer, Luke and Fox, Dieter and others},
  journal={arXiv preprint arXiv:2603.02115},
  year={2026}
}

@article{tan2025robo,
  title={Robo-Dopamine: General Process Reward Modeling for High-Precision Robotic Manipulation},
  author={Tan, Huajie and Chen, Sixiang and Xu, Yijie and Wang, Zixiao and Ji, Yuheng and Chi, Cheng and Lyu, Yaoxu and Zhao, Zhongxia and Chen, Xiansheng and Co, Peterson and others},
  journal={arXiv preprint arXiv:2512.23703},
  year={2025}
}

@article{chen2025sarm,
  title={SARM: Stage-Aware Reward Modeling for Long Horizon Robot Manipulation},
  author={Chen, Qianzhong and Yu, Justin and Schwager, Mac and Abbeel, Pieter and Shentu, Yide and Wu, Philipp},
  journal={arXiv preprint arXiv:2509.25358},
  year={2025}
}

@inproceedings{zhang2025rewind,
  title={ReWiND: Language-Guided Rewards Teach Robot Policies without New Demonstrations},
  author={Zhang, Jiahui and Luo, Yusen and Anwar, Abrar and Sontakke, Sumedh Anand and Lim, Joseph J and Thomason, Jesse and Biyik, Erdem and Zhang, Jesse},
  booktitle={Conference on Robot Learning},
  pages={460--488},
  year={2025},
  organization={PMLR}
}

@article{levy2026simulation,
  title={Simulation distillation: Pretraining world models in simulation for rapid real-world adaptation},
  author={Levy, Jacob and Westenbroek, Tyler and Huang, Kevin and Palafox, Fernando and Yin, Patrick and Omidshafiei, Shayegan and Kim, Dong-Ki and Gupta, Abhishek and Fridovich-Keil, David},
  journal={arXiv preprint arXiv:2603.15759},
  year={2026}
}

@inproceedings{wu2025simlauncher,
  title={SimLauncher: Launching Sample-Efficient Real-world Robotic Reinforcement Learning via Simulation Pre-training},
  author={Wu, Mingdong and Wu, Lehong and Wu, Yizhuo and Huang, Weiyao and Fan, Hongwei and Hu, Zheyuan and Geng, Haoran and Li, Jinzhou and Ying, Jiahe and Yang, Long and others},
  booktitle={2025 IEEE/RSJ International Conference on Intelligent Robots and Systems (IROS)},
  pages={7933--7940},
  year={2025},
  organization={IEEE}
}

@article{tao2024reverse,
  title={Reverse forward curriculum learning for extreme sample and demonstration efficiency in reinforcement learning},
  author={Tao, Stone and Shukla, Arth and Chan, Tse-kai and Su, Hao},
  journal={arXiv preprint arXiv:2405.03379},
  year={2024}
}

@inproceedings{xiong2025efficient,
  title={Efficient track anything},
  author={Xiong, Yunyang and Zhou, Chong and Xiang, Xiaoyu and Wu, Lemeng and Zhu, Chenchen and Liu, Zechun and Suri, Saksham and Varadarajan, Balakrishnan and Akula, Ramya and Iandola, Forrest and others},
  booktitle={Proceedings of the IEEE/CVF International Conference on Computer Vision},
  pages={11513--11524},
  year={2025}
}

@inproceedings{bellemare2017distributional,
  title={A distributional perspective on reinforcement learning},
  author={Bellemare, Marc G and Dabney, Will and Munos, R{\'e}mi},
  booktitle={International conference on machine learning},
  pages={449--458},
  year={2017},
  organization={Pmlr}
}

@inproceedings{wagenmaker2025steering,
  title={Steering Your Diffusion Policy with Latent Space Reinforcement Learning},
  author={Wagenmaker, Andrew and Zhang, Yunchu and Nakamoto, Mitsuhiko and Park, Seohong and Yagoub, Waleed and Nagabandi, Anusha and Gupta, Abhishek and Levine, Sergey},
  booktitle={Conference on Robot Learning},
  pages={258--282},
  year={2025},
  organization={PMLR}
}

@article{singh2024dextrah,
  title={Dextrah-rgb: Visuomotor policies to grasp anything with dexterous hands},
  author={Singh, Ritvik and Allshire, Arthur and Handa, Ankur and Ratliff, Nathan and Van Wyk, Karl},
  journal={arXiv preprint arXiv:2412.01791},
  year={2024}
}

@article{he2025viral,
  title={VIRAL: Visual Sim-to-Real at Scale for Humanoid Loco-Manipulation},
  author={He, Tairan and Wang, Zi and Xue, Haoru and Ben, Qingwei and Luo, Zhengyi and Xiao, Wenli and Yuan, Ye and Da, Xingye and Casta{\~n}eda, Fernando and Sastry, Shankar and others},
  journal={arXiv preprint arXiv:2511.15200},
  year={2025}
}

@article{deshpande2026molmob0t,
  title={MolmoB0T: Large-Scale Simulation Enables Zero-Shot Manipulation},
  author={Deshpande, Abhay and Guru, Maya and Hendrix, Rose and Jauhri, Snehal and Eftekhar, Ainaz and Tripathi, Rohun and Argus, Max and Salvador, Jordi and Fang, Haoquan and Wallingford, Matthew and others},
  journal={arXiv preprint arXiv:2603.16861},
  year={2026}
}

@inproceedings{ng2000algorithms,
  title={Algorithms for Inverse Reinforcement Learning},
  author={Ng, Andrew Y. and Russell, Stuart},
  booktitle={Proceedings of the Seventeenth International Conference on Machine Learning ({ICML})},
  pages={663--670},
  year={2000}
}

@inproceedings{abbeel2004apprenticeship,
  title={Apprenticeship learning via inverse reinforcement learning},
  author={Abbeel, Pieter and Ng, Andrew Y},
  booktitle={Proceedings of the twenty-first international conference on Machine learning},
  pages={1},
  year={2004}
}

@inproceedings{ziebart2008maximum,
  title={Maximum entropy inverse reinforcement learning.},
  author={Ziebart, Brian D and Maas, Andrew L and Bagnell, J Andrew and Dey, Anind K},
  booktitle={AAAI},
  volume={8},
  pages={1433--1438},
  year={2008},
  organization={Chicago, IL, USA}
}

@article{ho2016generative,
  title={Generative adversarial imitation learning},
  author={Ho, Jonathan and Ermon, Stefano},
  journal={Advances in neural information processing systems},
  volume={29},
  year={2016}
}

@article{wang2024rl,
  title={Rl-vlm-f: Reinforcement learning from vision language foundation model feedback},
  author={Wang, Yufei and Sun, Zhanyi and Zhang, Jesse and Xian, Zhou and Biyik, Erdem and Held, David and Erickson, Zackory},
  journal={arXiv preprint arXiv:2402.03681},
  year={2024}
}

@inproceedings{ma2025vision,
  title={Vision language models are in-context value learners},
  author={Ma, Yecheng Jason and Hejna, Joey and Fu, Chuyuan and Shah, Dhruv and Liang, Jacky and Xu, Zhuo and Kirmani, Sean and Xu, Peng and Driess, Danny and Xiao, Ted and others},
  booktitle={International Conference on Learning Representations},
  volume={2025},
  pages={33984--34009},
  year={2025}
}

@article{chen2026topreward,
  title={Topreward: Token probabilities as hidden zero-shot rewards for robotics},
  author={Chen, Shirui and Harrison, Cole and Lee, Ying-Chun and Yang, Angela Jin and Ren, Zhongzheng and Ratliff, Lillian J and Duan, Jiafei and Fox, Dieter and Krishna, Ranjay},
  journal={arXiv preprint arXiv:2602.19313},
  year={2026}
}

@article{hu2023imitation,
  title={Imitation bootstrapped reinforcement learning},
  author={Hu, Hengyuan and Mirchandani, Suvir and Sadigh, Dorsa},
  journal={arXiv preprint arXiv:2311.02198},
  year={2023}
}

@article{xiao2025self,
  title={Self-improving vision-language-action models with data generation via residual rl},
  author={Xiao, Wenli and Lin, Haotian and Peng, Andy and Xue, Haoru and He, Tairan and Xie, Yuqi and Hu, Fengyuan and Wu, Jimmy and Luo, Zhengyi and Fan, Linxi and others},
  journal={arXiv preprint arXiv:2511.00091},
  year={2025}
}

@inproceedings{guo2025improving,
  title={Improving vision-language-action model with online reinforcement learning},
  author={Guo, Yanjiang and Zhang, Jianke and Chen, Xiaoyu and Ji, Xiang and Wang, Yen-Jen and Hu, Yucheng and Chen, Jianyu},
  booktitle={2025 IEEE International Conference on Robotics and Automation (ICRA)},
  pages={15665--15672},
  year={2025},
  organization={IEEE}
}

@article{ye2023reinforcement,
  title={Reinforcement learning with foundation priors: Let the embodied agent efficiently learn on its own},
  author={Ye, Weirui and Zhang, Yunsheng and Weng, Haoyang and Gu, Xianfan and Wang, Shengjie and Zhang, Tong and Wang, Mengchen and Abbeel, Pieter and Gao, Yang},
  journal={arXiv preprint arXiv:2310.02635},
  year={2023}
}

@article{tao2024maniskill3,
  title={Maniskill3: Gpu parallelized robotics simulation and rendering for generalizable embodied ai},
  author={Tao, Stone and Xiang, Fanbo and Shukla, Arth and Qin, Yuzhe and Hinrichsen, Xander and Yuan, Xiaodi and Bao, Chen and Lin, Xinsong and Liu, Yulin and Chan, Tse-kai and others},
  journal={arXiv preprint arXiv:2410.00425},
  year={2024}
}

@inproceedings{xiang2020sapien,
  title={Sapien: A simulated part-based interactive environment},
  author={Xiang, Fanbo and Qin, Yuzhe and Mo, Kaichun and Xia, Yikuan and Zhu, Hao and Liu, Fangchen and Liu, Minghua and Jiang, Hanxiao and Yuan, Yifu and Wang, He and others},
  booktitle={Proceedings of the IEEE/CVF conference on computer vision and pattern recognition},
  pages={11097--11107},
  year={2020}
}

@inproceedings{wen2026fast,
  title={Fast-FoundationStereo: Real-time zero-shot stereo matching},
  author={Wen, Bowen and Dewan, Shaurya and Birchfield, Stan},
  booktitle={Proceedings of the IEEE/CVF Conference on Computer Vision and Pattern Recognition},
  pages={7513--7524},
  year={2026}
}

@inproceedings{yin2026object,
  title={Object-centric {3D} Motion Field for Robot Learning from Human Videos},
  author={Yin, Zhao-Heng and Yang, Sherry and Abbeel, Pieter},
  booktitle={Advances in Neural Information Processing Systems},
  volume={38},
  pages={62307--62327},
  year={2025}
}

@article{li2024planning,
  title={Planning-guided diffusion policy learning for generalizable contact-rich bimanual manipulation},
  author={Li, Xuanlin and Zhao, Tong and Zhu, Xinghao and Wang, Jiuguang and Pang, Tao and Fang, Kuan},
  journal={arXiv preprint arXiv:2412.02676},
  year={2024}
}

@article{haarnoja2018soft,
  title={Soft actor-critic algorithms and applications},
  author={Haarnoja, Tuomas and Zhou, Aurick and Hartikainen, Kristian and Tucker, George and Ha, Sehoon and Tan, Jie and Kumar, Vikash and Zhu, Henry and Gupta, Abhishek and Abbeel, Pieter and others},
  journal={arXiv preprint arXiv:1812.05905},
  year={2018}
}

@inproceedings{zhou2025efficient,
  title={Efficient online reinforcement learning fine-tuning need not retain offline data},
  author={Zhou, Zhiyuan and Peng, Andy and Li, Qiyang and Levine, Sergey and Kumar, Aviral},
  booktitle={International Conference on Learning Representations},
  volume={2025},
  pages={32343--32368},
  year={2025}
}

@inproceedings{wan2025lodestar,
  title={Lodestar: Long-horizon dexterity via synthetic data augmentation from human demonstrations},
  author={Wan, Weikang and Fu, Jiawei and Yuan, Xiaodi and Zhu, Yifeng and Su, Hao},
  booktitle={9th Annual Conference on Robot Learning},
  year={2025}
}

\newpage

\appendix

\section{Implementation Details}

\subsection{Iterative State Expansion and Policy Optimization}
\label{sec:ppo_exp_algo}

\subsubsection{K-Nearest-Neighbor Distance Computation}

We use a $k$-nearest-neighbor (kNN) novelty criterion to decide whether a newly generated state should be added to the buffer $\mathcal{B}$.
For all tasks, we set $k=50$, unless the buffer contains fewer than $50$ states, in which case we use all states in the buffer.
For each candidate simulator state $s$, we extract a low-dimensional geometric feature $\phi(s)$ and compare it against the states in the current buffer.
The kNN novelty score is defined as the average distance to the $k$ nearest states in the buffer:
\[
d_{\mathrm{KNN}}(s,\mathcal{B}) =
\frac{1}{k}
\sum_{s_j \in \mathcal{N}_k(s,\mathcal{B})}
d(\phi(s),\phi(s_j)).
\]
Here, $\mathcal{N}_k(s,\mathcal{B})$ denotes the $k$ nearest neighbors of $s$ in $\mathcal{B}$ under the task-specific metric $d(\cdot,\cdot)$.
A candidate state is added to the buffer only if
\[
d_{\mathrm{KNN}}(s,\mathcal{B}) > \epsilon,
\]
where $\epsilon$ is a novelty threshold.
We set the threshold so that approximately $10\%$ of rollout samples are added to the buffer during the first $10$ rounds.

\paragraph{Task-specific features.}
For all tasks, the kNN distance is computed from compact geometric features of the gripper/TCP and task-relevant objects.
Specifically, we use their positions and orientations extracted from the privileged simulator state, and normalize each component by a predefined task-specific range that covers the maximum variation we aim to collect during state expansion.
For Push Cube, the feature includes the TCP, cube, and target poses.
For Pack Cubes, the feature includes the TCP, container, and two cube poses, with the two cubes ordered consistently.
For Flip Hamburger, the feature includes the TCP, hamburger, and wall poses.
Since the hamburger is approximately symmetric around one local axis, we ignore the corresponding rotation component when computing the distance, so that physically similar rotations are not treated as novel states.
The kNN novelty score $d_{\mathrm{KNN}}(s,\mathcal{B})$ is computed in this normalized feature space.

\subsubsection{Details of State Expansion and Policy Optimization}

As described in the main paper and summarized in Algorithm~\ref{alg:vsr}, we start from a PPO~\citep{schulman2017proximalpolicyoptimizationalgorithms} policy trained in the original reset region and iteratively alternate between state expansion and policy optimization. The state buffer $\mathcal{B}$ is initialized with $1000$ states sampled from the original reset region for Push Cube and Flip Hamburger. For Pack Cubes, it is initialized with $2000$ states: $1000$ initial reset states and $1000$ states in which the first cube has already been placed in the container. At each expansion round (Algo.~\ref{alg:vsr} Lines 4--14), we sample seed states from which $\pi_{\mathrm{sim}}$ has a non-zero success rate and run $N_{\mathrm{expand}}=400$ noisy rollouts (Algo.~\ref{alg:vsr} Lines 7--9). Candidate states satisfying the kNN novelty criterion are added to the buffer (Lines 10--13).

After each expansion round, we construct the balanced reset distribution $\rho_{\mathcal{B}}$ from newly added and older states (Algo.~\ref{alg:vsr} Lines 15--16), and perform $25$ PPO update iterations (Algo.~\ref{alg:vsr} Line 17). Each iteration collects rollouts from $1024$ parallel environments, with half of the environments initialized from $\mathcal{B}^{\text{new}}$ and half from $\mathcal{B}^{\text{old}}$. This sampling lets the policy adapt to newly discovered states while maintaining performance on previously covered regions. For all tasks, we run $N_{\mathrm{round}}=250$ expansion rounds (Algo.~\ref{alg:vsr} Lines 4--18). The resulting state buffer contains $7186$ feasible states for Push Cube, $6106$ for Flip Hamburger, and $18371$ for Pack Cubes.

\textbf{Reward.} To facilitate policy learning during state expansion, the PPO updates use a task-specific dense reward function consisting of stage-dependent terms (e.g., reaching, goal-directed movement, and task completion) with pose/contact penalties. Since this dense reward does not directly optimize time-to-success, after expansion we fine-tune the resulting policy with $r=-1$ per step and termination upon success, consistent with Eq.~\eqref{eq:value_obj}, using reset states sampled uniformly from the final buffer $\mathcal{B}$ ($500$M environment steps). This fine-tuning reduces the average episode length while maintaining or improving success rates in simulation. The fine-tuned policy serves as the final $\pi_{\mathrm{sim}}$ used for value labeling (Sec.~\ref{sec:value_label_dist}).

\subsection{Value Labeling and Distillation}
\label{sec:value_label_dist}

\subsubsection{Value Labeling}

As described in the main paper, after completing state expansion and policy optimization, we use the final simulation policy $\pi_{\mathrm{sim}}$ to generate value labels for states in the buffer $\mathcal{B}$.
For each state $s_0 \in \mathcal{B}$, we roll out $\pi_{\mathrm{sim}}$ in simulation and record point-cloud observations along the trajectory.
For efficiency, we store observations and labels every four environment steps. 

Each sampled state is labeled by its negative distance to success.
If a rollout succeeds at timestep $T_{\mathrm{succ}}$, then a sampled state at timestep $t$ is assigned the raw label
\[
    \tilde{y}_t = -(T_{\mathrm{succ}} - t).
\]
Thus, states closer to success receive larger values, with the success state receiving value $0$.
If the rollout fails, we assign all sampled states in that trajectory the minimum raw label
\[
    \tilde{y}_t = -H,
\]
where $H$ is the maximum episode length of the corresponding task.
In our experiments, $H=120$ for Push Cube and Flip Hamburger, and $H=150$ for Pack Cubes.

To make the subsequent value distillation training numerically easier, we rescale all labels by a constant factor of $0.04$:
\[
    y_t = 0.04 \, \tilde{y}_t .
\]

This produces a supervised dataset
\[
    \mathcal{D}=\{(o_t,y_t)\},
\]
where $o_t$ denotes the recorded point-cloud observation at timestep $t$.

\subsubsection{Value Distillation}

After obtaining value labels from simulation, we distill them into a vision-based value function $V_\psi$.
For each simulator state $s$, let $o_s$ denote its corresponding observation.
We train $V_\psi$ to predict the value label from $o_s$, so that the learned value function can be used in the real world without access to simulator states.
To reduce the visual sim-to-real gap, we represent $o_s$ as a point cloud augmented with per-point object segmentation labels.
The segmentation labels are obtained from a segmentation tracker.

\paragraph{Distributional value prediction.}
Rather than directly regressing a scalar value, we use distributional value prediction.
Let the rescaled value range be $[-C,0]$, where $C=0.04H$ for each task.
We divide this range into $K=100$ uniformly spaced bins with centers
\[
    z_j = -C + \frac{j-1}{K-1}C,
    \qquad j=1,\ldots,K.
\]
The network outputs a categorical distribution
\[
    p_\psi(j \mid o_s) = \mathrm{softmax}(f_\psi(o_s))_j
\]
over these bins.

To train this distributional predictor, we convert each continuous value label $y_s$ into a target categorical distribution $\Pi_K(y_s)$ over the same bins.
Let $\bar{y}_s=\mathrm{clip}(y_s,-C,0)$.
We define $\Pi_K(y_s)$ by linearly interpolating $\bar{y}_s$ onto its two nearest bin centers.
Specifically, let $\ell$ and $u$ be the lower and upper bin indices such that
\[
    z_\ell \leq \bar{y}_s \leq z_u,
    \qquad
    u=\ell+1.
\]
For non-boundary values, the target distribution is
\[
    \Pi_K(y_s)_j =
    \begin{cases}
    \dfrac{z_u-\bar{y}_s}{z_u-z_\ell}, & j=\ell, \\[0.8em]
    \dfrac{\bar{y}_s-z_\ell}{z_u-z_\ell}, & j=u, \\[0.8em]
    0, & \text{otherwise}.
    \end{cases}
\]
If $\bar{y}_s$ lies on the boundary of the value range, all probability mass is assigned to the corresponding endpoint bin.
We train the network with the cross-entropy loss
\[
    \mathcal{L}_{\mathrm{value}}(\psi)
    =
    \mathbb{E}_{(o_s,y_s)}
    \left[
        \mathrm{CE}\big(\Pi_K(y_s), p_\psi(\cdot \mid o_s)\big)
    \right].
\]
At test time, the scalar value estimate is computed as the expectation over bin centers:
\[
    V_\psi(o_s)
    =
    \sum_{j=1}^{K}
    p_\psi(j \mid o_s) z_j .
\]

\paragraph{Network architecture.}
The input point cloud is downsampled to $N=2000$ workspace-normalized points.
Each point is represented by its 3D coordinate and a one-hot object segmentation label.
We use a PointTokenizer to convert the point cloud into local tokens.
Specifically, we first sample $512$ center points using farthest point sampling.
For each center point, we group its $32$ nearest neighbors using KNN.
For each local group, the input feature of each neighbor is the concatenation of its absolute coordinate, coordinate relative to the group center, and one-hot segmentation label.
This local feature is projected to a $384$-dimensional feature, max-pooled over the $32$ neighbors, and passed through another linear layer to produce a $384$-dimensional token.

We add a learned position embedding to each token.
The position embedding is computed from the center coordinate through a two-layer MLP.
We then prepend a learnable aggregation token, resulting in a token sequence of length $1+512=513$.
The sequence is processed by a Transformer encoder with hidden dimension $384$, $6$ layers, $12$ attention heads, feed-forward dimension $1536$, and dropout rate 0.2.

The output corresponding to the aggregation token is used as the global point-cloud representation.
We project it to a $512$-dimensional feature with a linear layer followed by layer normalization.

The value head is a four-layer MLP with hidden width $1024$ and ReLU activations.
It takes the $512$-dimensional global point-cloud feature as input and outputs $K=100$ logits, corresponding to the $100$ value bins.
After applying a softmax, these logits define the categorical value distribution $p_\psi(\cdot \mid o_s)$.
The scalar value used for reward shaping is computed as the expectation over the bin centers.

\paragraph{Depth and Point-Cloud Processing.}
Accurate depth is essential for constructing the point-cloud observation $o_s$, yet real-world depth estimation is inevitably noisy. We mitigate this from several angles. First, rather than using the depth maps produced directly by the RealSense camera, we feed the camera's two raw IR (stereo) images into Fast-FoundationStereo~\citep{wen2026fast} to recover depth, which yields more accurate and consistent estimates. Second, we find that the depth values near object boundaries remain particularly noisy, so during simulation training we apply a data augmentation that adds random noise to the depth of object edges, following~\cite{yin2026object}, making the value network robust to this effect. Finally, we additionally adopt the flying point augmentation of~\cite{li2024planning}, which randomly perturbs a small fraction of points in the point cloud with large noise.

\paragraph{Training details.}
We train the value network with a batch size of $400$ for $2000$ epochs.
Training is performed on a single node with $8$ NVIDIA A800 GPUs.
Depending on the task and dataset size, value distillation takes approximately $12$--$16$ hours.

\subsection{Online Reinforcement Learning}
\label{sec:online_rl}
We use the Noise-Aliased variant of DSRL (DSRL-NA) \citep{wagenmaker2025steering} for online reinforcement learning.

Let $\pi_{\mathrm{dp}}$ denote the pretrained diffusion policy, which is kept frozen throughout RL training.
The SAC~\citep{haarnoja2018soft} actor is a latent-noise steering policy: it takes three RGB images (including two third-person camera views and one wrist-camera view), together with robot proprioception as input.
The image inputs are encoded with a compact CNN, concatenated with robot proprioception, and passed to an MLP that parameterizes a tanh-squashed Gaussian distribution over latent-noise action chunks.
A sampled latent-noise chunk is then decoded by $\pi_{\mathrm{dp}}$ into a robot action chunk of length 4.

Following DSRL-NA, we use two twin-Q critics: an action-space critic $Q^A(s,a)$ and a latent-noise-space critic $Q^W(s,w)$.
Both use the same RGB/proprioception encoder design as the actor, followed by MLP Q-heads; $Q^A$ additionally conditions on decoded action chunks, while $Q^W$ conditions on latent-noise chunks.
$Q^A$ is trained with temporal-difference learning on decoded actions. $Q^W$ is trained by distilling $Q^A(s,\pi_{\mathrm{dp}}(s,w))$, allowing the SAC actor to be optimized directly in the diffusion latent-noise space.
During evaluation, we use the deterministic SAC policy, i.e., the mean action of the actor before diffusion decoding.

For VSR, we freeze the sim-to-real value function $V_\psi$ throughout RL training and use the shaped reward $r_{\text{real}}(o)=V_\psi(o)+\alpha\,r_{\text{binary}}$ (Sec.~\ref{section:real-world_RL}), with $V_\psi$ normalized to $[-1,0]$. For Robometer, we use the same form, replacing $V_\psi(o)$ with its predicted progress reward normalized to $[-1,0]$.
We set $\alpha = 0.2$ for both methods and across all tasks.

\section{Task Settings}
\label{sec:tasks_details}
\begin{figure}[t]
    \centering
    \includegraphics[width=0.9\textwidth]{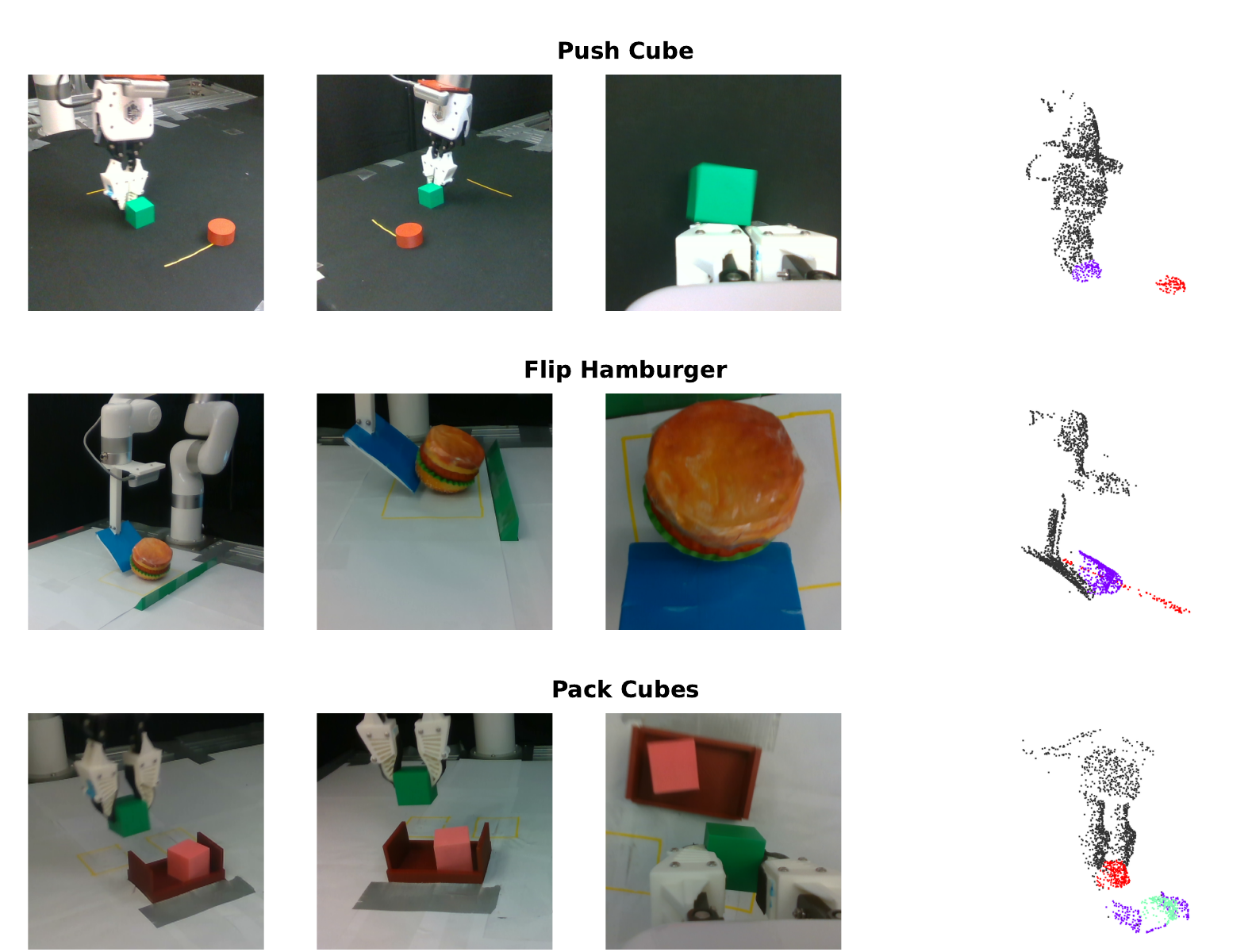}
    \caption{Example observations for the three manipulation tasks. In the point clouds, different colors denote different segmentation labels.}
    \label{fig:obs_examples}
\end{figure}

We build all simulation environments in ManiSkill3~\cite{tao2024maniskill3}, with SAPIEN~\cite{xiang2020sapien} used as the underlying physics simulation and rendering backend.

Across all tasks, the gripper is modeled as rigid in simulation, while the real-world gripper is soft.
This introduces a dynamics gap between simulation and the real world.
Despite this gap, the simulation-trained value function remains effective when transferred to real-world experiments.

\paragraph{Push Cube.}
The cube has a side length of $4~\mathrm{cm}$.
The target cylinder has a radius of $2.5~\mathrm{cm}$ and a height of $2.5~\mathrm{cm}$.

\paragraph{Flip Hamburger.}
The shovel used in the real-world setup is 3D-printed with TPU, making it slightly compliant, whereas the simulated shovel is modeled as rigid.
The wall height is $3~\mathrm{cm}$ in the standard setting.
For the sim-to-sim transfer setting, we increase the wall height to $4~\mathrm{cm}$.
The hamburger has a bottom radius of approximately $5~\mathrm{cm}$ and a height of approximately $8~\mathrm{cm}$.
In simulation, the hamburger is modeled as a rigid body, and its collision shape is approximated by a convex hull.
In the real world, the toy hamburger is elastic, with only the bottom part being relatively rigid.
These differences create a noticeable dynamics gap, yet our value function still provides useful guidance after transfer.

\paragraph{Pack Cubes.}
The container has a width of $10~\mathrm{cm}$ along the $y$-axis and a length of $6~\mathrm{cm}$ along the $x$-axis.
The base has a depth of $0.5~\mathrm{cm}$.
The front and back walls have a height of $1~\mathrm{cm}$, while the two side walls have a height of $4~\mathrm{cm}$, matching the cube height.
The taller side walls are designed to prevent a shortcut strategy in which the robot first randomly drops the first cube into the container and then pushes it aside with the second cube to make space.

We collect a small set of expert demonstrations to train the base diffusion policy for each task. Specifically, we use 15 demonstrations for Push Cube, 10 for Flip Hamburger, and 30 for Pack Cubes.

We provide example observations for all three tasks in Figure~\ref{fig:obs_examples}. The DSRL policy takes the cropped RGB images as input, while the sim-to-real value function takes the corresponding segmentation-labeled point cloud.

\section{More Experiment Results}

\subsection{Coverage \& Characteristics of Expanded States}

\begin{figure}[h]
        \centering
        \includegraphics[width=0.5\linewidth]{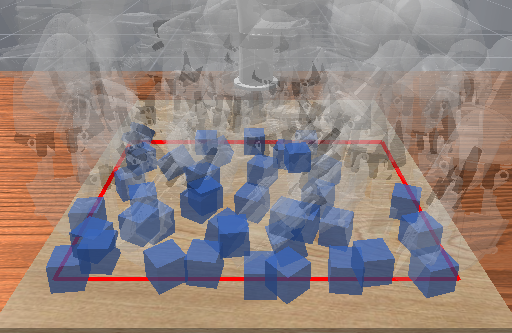}
        \caption{Spatial coverage of expanded states on Push Cube. The red rectangle marks the horizontal projection of the task workspace used during expansion. The collected states broadly cover this workspace.}
        \label{fig:cover}
\end{figure}

\begin{figure*}[h]
    \centering
    \includegraphics[width=\linewidth]{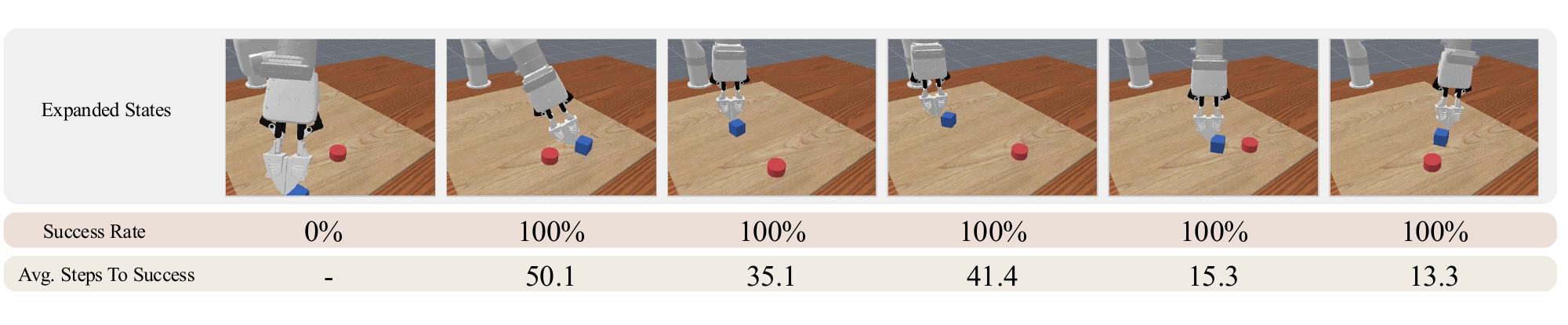}
    \caption{Representative states collected from our state expansion process. We show the success rate and average steps to success of $\pi_{\mathrm{sim}}$ from each state. 
    The variation in average steps to success across these configurations provides fine-grained supervision for value learning.
    }
    \label{fig:value-demo}
\end{figure*}

Here, we show the visual demonstration for state expansion coverage of Push Cube task in Fig.~\ref{fig:cover}, and the representative states as well as the performance of $\pi_{\mathrm{sim}}$ when initialized from them in Fig.~\ref{fig:value-demo}.

\subsection{Real World RL Training Curves}
\label{sec:real-rl-curve}
\begin{figure}[h]
    \centering
    \includegraphics[width=\linewidth]{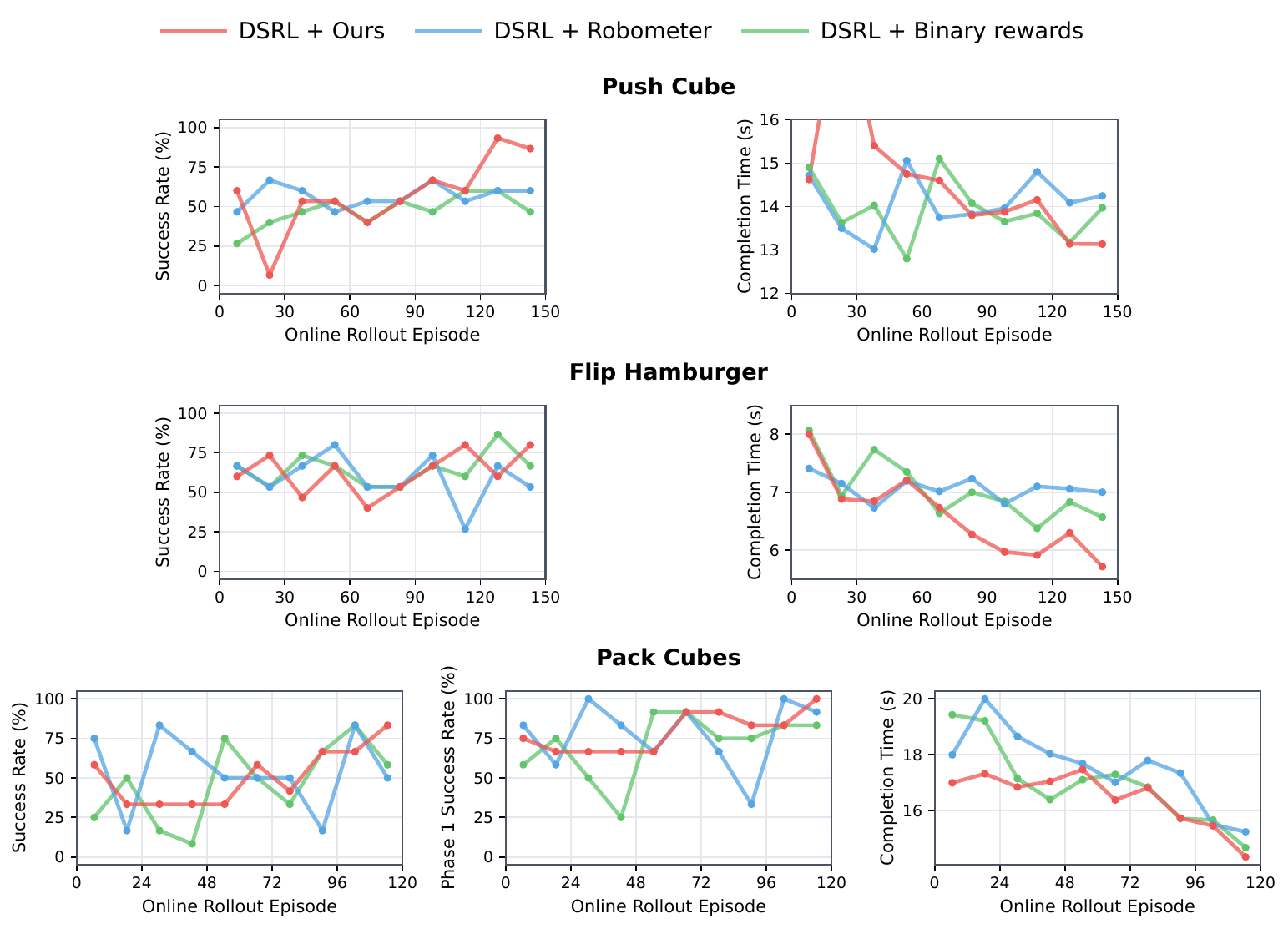}
    \caption{Real-world RL training curves across 3 real-world tasks. The online rollout budget is split into 10 windows, and we plot the metrics within each window. Note that these are not evaluation results.}
    \label{fig:online_rl_success}
\end{figure}

We present the real-world RL training curves for all three tasks in Figure~\ref{fig:online_rl_success}. Across all three tasks, our method shows a consistent increase in success rate and a consistent decrease in completion time over the course of online RL training.

\section{Limitations}
\label{sec:limitation}
While our real-world experiments show that the learned value function tolerates moderate sim-to-real dynamics discrepancies, its transfer may still degrade under a large dynamics gap. When the gap is severe, simulation can admit short-cut behaviors that are physically unrealizable in the real world, causing the value function to give erroneous estimates that mislead downstream RL. Characterizing which dynamics gaps most degrade transfer, and thereby delineating the capability boundary of value sim-to-real, is an important direction for future work.

\end{document}